%% file: main.tex
\pdfoutput=1

\documentclass[10pt,twocolumn,letterpaper]{article}

\usepackage[pagenumbers]{cvpr}

\input{preamble}

\definecolor{cvprblue}{rgb}{0.21,0.49,0.74}
\usepackage[pagebackref,breaklinks,colorlinks,allcolors=cvprblue]{hyperref}

\title{Chain of Frames Requires Autoregressive Generation}

\author{Pablo Acuaviva \qquad Sebastian Stapf \qquad Aram Davtyan \qquad Paolo Favaro\\
Computer Vision Group, Institute of Computer Science, University of Bern\\
{\tt\small pablo.acuavivahuertos@unibe.ch}\\
{\small\url{https://pabloacuaviva.github.io/chain-of-frames-requires-ar/}}
}

\begin{document}
\maketitle
\input{sec/0_abstract}
\input{sec/fig_overview}
\input{sec/1_intro}
\input{sec/2_related}
\input{sec/3_formulation}
\input{sec/4_setup}
\input{sec/5_results}
\input{sec/6_conclusion}
\input{sec/acknowledgments}
\input{sec/7_llm_statement}
{
    \small
    \bibliographystyle{ieeenat_fullname}
    \bibliography{references}
}

\input{sec/X_suppl}

\end{document}

%% file: preamble.tex
\usepackage{amsthm}
\newtheorem{proposition}{Proposition}
\theoremstyle{remark}

\input{figures/palette}
\newcommand{\pmci}[1]{\,{\footnotesize$\pm$#1}}
\usepackage{colortbl}
\newcommand{\markdirect}{\makebox[0.75em][c]{\textcolor{schemedirect}{\scalebox{0.62}{$\blacksquare$}}}}
\newcommand{\markjoint}{\makebox[0.75em][c]{\textcolor{schemejoint}{\raisebox{-0.12ex}{\scalebox{1.45}{$\bullet$}}}}}
\newcommand{\markar}{\makebox[0.75em][c]{\textcolor{schemear}{\scalebox{0.7}{$\blacktriangle$}}}}

%% file: figures/palette.tex
\definecolor{ink}{HTML}{000000}
\definecolor{pencil}{HTML}{4A4A4A}
\definecolor{pencillight}{HTML}{8D8D8D}
\definecolor{quad}{HTML}{A8BED6}
\definecolor{schemedirect}{HTML}{8D8D8D}
\definecolor{schemejoint}{HTML}{3D64B3}
\definecolor{schemear}{HTML}{C65A2E}
\definecolor{pencilgreen}{HTML}{3E8F52}
\definecolor{pencilpurple}{HTML}{A94E9B}
\definecolor{pencilbrown}{HTML}{8C6A3E}

%% file: sec/0_abstract.tex
\begin{abstract}
Video models are increasingly used as visual problem solvers, and their
frames are often read as the steps of a solution, a chain of frames
analogous to chain of thought in language models. A language model writes its
chain token by token, whereas most video models denoise all frames jointly.
We show that such models fall behind autoregressive ones as solutions grow
longer. Both schemes apply the same network iteratively, but autoregression
completes each frame or block before generating the next. We hypothesize that
autoregression
makes sequential tasks easier to learn by breaking them down into a sequence
of simple transitions. A joint model is instead trained at every denoising
step to predict the entire sequence, so it must span increasingly large jumps
from the initial state to later frames, and these jumps are harder to learn
than the transition from one frame to the next. We investigate this
hypothesis by fine-tuning video models under both schemes on Game of Life and
on logic puzzles. Adding denoising steps does not close the accuracy gap. Our
results suggest that solving sequential tasks through a chain of frames
requires autoregressive generation.
\end{abstract}

%% file: sec/fig_overview.tex
\begin{figure*}[t]
  \centering
  \includegraphics[width=\textwidth]{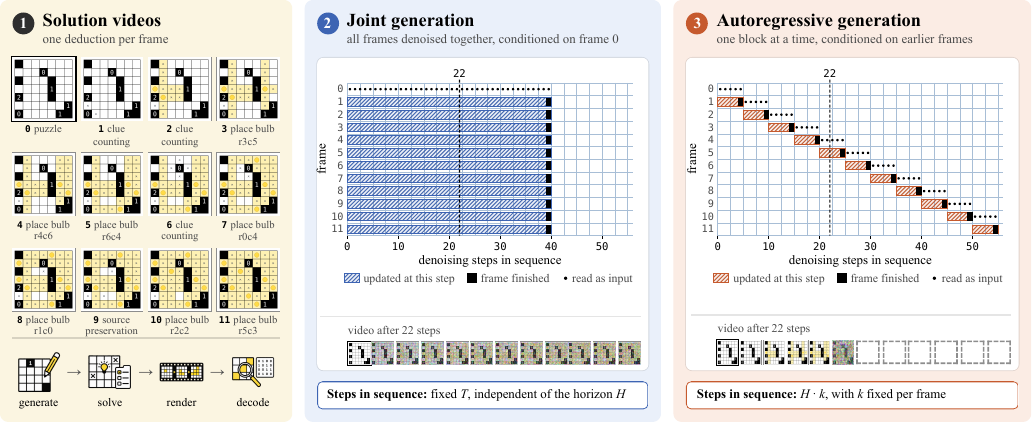}
  \caption{\textbf{Solution videos and the two generation
    schemes.} (1)~An Akari video from our data pipeline, whose four
    stages are shown below the frames (Sec.~\ref{sec:setup}). Frame~0 is the puzzle,
    each later frame is named by the technique it applies, and frame~11 is the
    solution. (2,~3)~The denoising steps each scheme runs to generate frames 1
    to 11, on a common axis. Below each schedule is the video after 22 steps, with noise drawn for illustration.
    Joint generation runs $T$ steps at every horizon. Autoregressive (AR) generation runs $k$
    steps per frame, so the number of steps it runs in sequence grows with the
    number of frames (Sec.~\ref{sec:formulation}).}
  \label{fig:overview}
\end{figure*}

%% file: sec/1_intro.tex
\section{Introduction}
\label{sec:intro}

Video models are increasingly studied as visual problem solvers. They solve mazes
by moving a marker along a valid path to the goal, frame by frame
\cite{wiedemer2025video,vrbench2025reasoning}, and fine-tuned models have
been applied to ARC-style puzzles, cellular automata, and grid-world
planning
\cite{acuaviva2025generation,acuaviva2025rethinking,li2025imagine,xu2026visual}.
Since a video unfolds in time, it is natural to read its frames as the steps
of a solution: as a language model reasons token by token, a video model
would reason frame by frame, in a \emph{chain of frames}
\cite{wiedemer2025video}.

Frames can show the steps of a solution, but it is unclear how a video model
learns to compose them. The same ability matters for predicting physical
processes, where each interaction changes what happens next, so understanding
it could help video models predict long physical sequences more faithfully.

Many video models use diffusion or flow matching to generate a clip through
denoising steps that update all frames jointly, with bidirectional attention
across time \cite{yin2025slow}, or autoregressively, by denoising successive
frames or blocks conditioned on earlier outputs
\cite{huang2025self,sandai2025magi} (\cref{fig:overview}). Both schemes
repeatedly apply a network with shared parameters, but organize the
computation differently.

The repeated updates in joint generation suggest that reasoning could occur
across denoising steps. Wang et al.~\cite{wang2026demystifying} observe
candidate solutions that emerge early and converge to one answer, and
interpret this as a \emph{chain of steps} that selects and refines a solution.
A diffusion model's estimate of the clean sample, however, approximates the
posterior mean given the current noisy input. When several answers are
plausible, this estimate starts as a superposition of them and sharpens as
noise is removed, as in annealing. The pattern is therefore not by itself
evidence of stepwise reasoning. Maze-solving models have also been found to
commit to a plan early in denoising, with longer mazes benefiting from
chained generations \cite{planearly2026reason}. It remains unclear whether
denoising steps support solutions in which every transition depends on the
one before.

Evidence from controlled prediction tasks points to benefits from explicitly
generating intermediate states. Finzi et al.~\cite{finzi2026epiplexity}
compare direct prediction of the final state with autoregressive prediction
through intermediate states on an elementary cellular automaton. Beyond a
compute threshold, autoregression achieves a shorter combined description of
the model and data, suggesting more effective use of computation. In video
diffusion, joint generation falls behind blockwise and frame-wise generation
on chains of physical collisions, and more denoising steps do not close the
gap \cite{diazchao2026seriality}. Sequential generation also outperforms
joint generation on videos of a Rubik's cube under prescribed moves
\cite{guo2026scaling}. 

Building on these results, we hypothesize that autoregressive training makes
sequential tasks easier to learn by breaking them down into a sequence of
simple transitions. The model is trained to predict short transitions from
clean earlier states and can chain them into longer solutions. Joint
training instead asks the model to recover the entire clean sequence at every
noise level (\cref{sec:formulation}). All predicted frames share the same
noise level. At high noise, intermediate frames provide little useful
information, leaving later states to be inferred largely from the initial
state. Learning these longer compositions may be harder than learning the
transition from one frame to the next. At low noise, the model can recover each frame
largely from its own noisy input, reducing the need to learn transitions from
earlier states. These two effects limit the use of denoising steps for
composing such transitions. Experiments on serial tasks in language models
support the benefit of learning through intermediate steps
\cite{li2024chain}. Related theory identifies limits on single-pass
computation in fixed-depth transformers \cite{merrill2023parallelism} and
shows how generating and reusing intermediate results can expand their
computational power \cite{merrill2024expressive,li2024chain}.

To test these ideas, we need solution sequences in which every state can be
checked. We introduce a dataset of about 3.3 million solution videos for 50
puzzle games and Sudoku with extra rules. A common pipeline generates each
puzzle, solves it by documented techniques, and renders its intermediate
states. Every frame can be decoded back to a discrete board state and
checked, and new games can be added to the pipeline (\cref{sec:setup}, Appendices~\ref{sec:appendix_dataset} and~\ref{sec:appendix_sudoku}).

We compare direct prediction of the final frame, joint generation, and
autoregressive generation using the same video backbones, task instances, and
fine-tuning recipe. Conway's Game of Life tests repeated application of a
fixed update rule. In ten logic puzzle games, the model must also choose what to
deduce next.  We compare accuracy across solution lengths and increase
the number of denoising steps. We edit intermediate frames during
sampling and reorder training trajectories to test whether predictions depend
on earlier states and their logical order.

We find that autoregressive generation's advantage grows as solutions become
longer. The accuracy gap remains when we add denoising steps. Frame edits in
Game of Life indicate that joint models do not consistently compute each
state from the one before it. In Akari, shuffling intermediate training
frames sharply reduces autoregressive accuracy but does not reduce joint
accuracy. Joint generation benefits from intermediate frames without
relying on their order. 

Our contributions are:
\begin{itemize}
  \item A controlled comparison of direct, joint, and autoregressive
    prediction on Game of Life and logic puzzles, showing how their accuracy
    changes as solutions grow longer.
  \item An analysis of what each generation scheme is trained to predict,
    together with experiments that test the effects of additional denoising,
    intermediate states, and logical order.
  \item A large dataset of checkable solution videos and a common pipeline
    that generates, solves, renders, and decodes puzzles across 50 games and
    Sudoku variants.
\end{itemize}

%% file: sec/2_related.tex
\section{Related Work}
\label{sec:related}

\paragraph{Reasoning with video generation.}
Wiedemer et al.~\cite{wiedemer2025video} show that video models can solve
many vision tasks zero-shot, including simple reasoning problems such as
mazes, and describe frame-by-frame generation as a chain of frames.
Yang et al.~\cite{vrbench2025reasoning} find that sampling several videos at
test time improves fine-tuned video models on maze solving. Studies disagree on where the computation
happens. Wang et al.~\cite{wang2026demystifying} place reasoning mainly along
the denoising steps, since replacing all frames with noise at one step lowers
accuracy far more than replacing one frame at every step. They argue that
the early candidates are not generic diffusion artifacts, since they are semantically coherent and more
frequent in a model fine-tuned for reasoning. The annealing account of \cref{sec:intro} predicts both
observations as well, since a posterior mean superposes valid answers and
fine-tuning on a task moves probability mass onto such answers. Jun et
al.~\cite{jun2026temporal} instead search along time, restarting
generation from prefixes of the video that pass a verifier. Li et
al.~\cite{li2026thinking} treat the number of generated frames as a test-time
budget and find that longer clips, denoised together, generalize better to
larger mazes and longer paths.

\paragraph{Autoregressive and joint generation.}
Most video diffusion transformers denoise all frames of a clip together with
bidirectional attention \cite{yin2025slow,huang2025self}. Among autoregressive
variants, Diffusion Forcing trains every frame with its own noise level, so
that later frames can be generated before earlier ones are fully denoised
\cite{chen2024diffusion}. Rolling Diffusion denoises a sliding window in which
later frames are noisier \cite{ruhe2024rolling}, and MAGI-1 starts each chunk
once the one before it is partly denoised \cite{sandai2025magi}. CausVid
distills a bidirectional teacher into a causal student \cite{yin2025slow}, and
Self Forcing trains such a student on its own rollouts \cite{huang2025self}.
In language modeling, block diffusion interpolates between the two schemes,
generating blocks in sequence and denoising the tokens within each block, with
perplexity improving as the blocks shrink \cite{arriola2025block}. In masked diffusion language
models, choosing the decoding order by the model's confidence greatly improves accuracy on Sudoku
\cite{kim2025train}, and such models tend to fill the easier cells first
without supervision on the order \cite{zhong2026parallelism}.

Two studies compare the schemes directly. Diaz Chao et
al.~\cite{diazchao2026seriality} find that smaller blocks improve steadily
toward frame-wise generation, and Guo et al.~\cite{guo2026scaling} find that
joint generation completes no full sequence of moves on the Rubik's cube. We extend the comparison to logic puzzles and analyze
what the denoising steps of each scheme are trained to predict
(Sec.~\ref{sec:formulation}).

\paragraph{Expressivity of chain of thought and diffusion.}
Feng et al.~\cite{feng2023towards} show that bounded-depth transformers
cannot directly solve arithmetic or linear equations unless
$\mathsf{TC}^0 = \mathsf{NC}^1$, yet can solve them by writing out the
derivation. The
power of chain of thought grows with its length, from logspace with
logarithmically many steps to exactly the problems in $\mathsf{P}$ with
polynomially many \cite{merrill2024expressive}. Masked diffusion language models also gain expressivity
with the number of decoding rounds, since each round commits tokens that
later rounds condition on. With logarithmically many rounds they solve
parallelizable problems that chain of thought cannot solve in as few steps
\cite{svete2026reasoning}, but in the worst case they need sampling steps
linear in the sequence length to keep sequence-level error low
\cite{feng2025theoretical}. A continuous joint video model, by contrast, finishes no frame
before the last denoising step (Sec.~\ref{sec:formulation}).

\paragraph{Benchmarks for video generation and reasoning.}
General video benchmarks use automatic evaluators to score visual quality,
consistency with the prompt \cite{huang2024vbench}, and physical and
commonsense plausibility \cite{zheng2025vbench2}. The physical understanding
of current models remains limited and unrelated to how realistic their videos
look \cite{motamed2025physics}. Reasoning benchmarks differ in what they
score. Some follow the agent across frames \cite{vrbench2025reasoning} or
check the whole trajectory for some tasks \cite{chen2025tivibench}, and
others rate whole videos with a vision-language model \cite{guo2025mmecof}.
Scoring only the final frame credits correct answers reached through invalid
intermediate frames \cite{li2025beyond}. Our pipeline decodes every generated
frame to a board state and checks it exactly, without a learned judge.

\paragraph{Puzzle corpora.}
Existing collections of logic puzzles pose them as reinforcement-learning
environments \cite{estermann2024puzzles}, check the intermediate board states
of a solution against each puzzle's rules \cite{waugh2026pencil}, or evaluate
Sudoku variants and record expert solves as text and action logs
\cite{seely2025sudoku}. We instead show each deduction as one frame of a
solution video.

%% file: sec/3_formulation.tex
\section{Problem Formulation}
\label{sec:formulation}

Both schemes apply the same network many times. To explain why they should
still differ on long solutions, we first define the two samplers and count
the evaluations each runs in sequence (\cref{sec:samplers}), and then compare
what an evaluation is trained to predict (\cref{sec:targets}).

\subsection{Joint and autoregressive sampling}
\label{sec:samplers}

\paragraph{Setting.}
A task instance is given by a conditioning $c$, the rendered initial state of
a game or grid together with any prompt. From $c$, the model generates a video
$x = (x^1, \dots, x^H)$ of $H$ frames by sampling $p_\theta(x \mid c)$, and a
decoder maps each frame to a discrete state that can be checked against the
rules of the task. The schemes share the network $f_\theta$, the
training data and the recipe, and differ in how they produce the $H$
frames from $c$ and Gaussian noise.

To compare how deep a computation each scheme can carry out, we count
the network evaluations that must run one after another. One forward pass of
$f_\theta$ has a fixed depth, and the integrator update between two
evaluations adds only constant depth. The depth of the whole computation
from $c$ and the noise to the finished video, the \emph{serial depth} of the
sampler, therefore grows in proportion to this count. We consider Gaussian or
flow-matching denoising of continuous frames. Masked discrete diffusion,
whose rounds commit symbols \cite{svete2026reasoning}, is outside this
formulation.

\paragraph{Flow matching.}
Both schemes train $f_\theta$ by flow matching on the rectified-flow path
\cite{lipman2023flow,liu2023flow}. For a clean video $y$ and Gaussian noise
$\varepsilon$, the input at noise level $s \in [0, 1]$ is
$x_s = (1 - s)\, y + s\, \varepsilon$. The network $f_\theta(x_s, s, c)$ is
trained with a squared error to predict the velocity $\varepsilon - y$, and a
sampler integrates it from $s = 1$ to $s = 0$, one evaluation per denoising
step. Its clean-video estimate is $\hat y = x_s - s\, f_\theta$.

\paragraph{Joint denoising.}
The standard sampler denoises all $H$ frames together. Starting from noise, it
runs $T$ evaluations of $f_\theta$. Each evaluation attends across all frames
of the current iterate $x_s$ and returns the score or velocity at noise level
$s$, and the integrator moves $x_s$ toward the data. No frame is finished
before another, and the only state passed from one evaluation to the next is
$x_s$ itself, which the diffusion framework requires to be a noisy version of
the final video. $T$ is a sampler setting chosen independently of $H$ and
of $c$.

\paragraph{Autoregressive generation.}
The autoregressive (AR) sampler factorizes
$p_\theta(x \mid c) = \prod_{i=1}^{H} p_\theta(x^i \mid x^{<i}, c)$ and
samples each factor by diffusion over a single frame. Frame $i$ is denoised in
$k$ evaluations of $f_\theta$, conditioned on the finished frames $x^{<i}$,
and is then appended to them. The sampler runs $H \cdot k$ evaluations in
sequence, so its serial depth grows with the number of frames. With blocks of
$b$ frames, each denoised jointly in $k$ evaluations, it runs
$(H/b) \cdot k$, and joint denoising is the special case of a single block, $b = H$ with $k = T$.
We write the analysis for $b = 1$, the block size of our experiments.

The scheme is set by what the sampler conditions on, not by how $f_\theta$ is
trained. CausVid trains with noisy context \cite{yin2025slow} and Self Forcing
on its own rollouts \cite{huang2025self}, and both sample each block
conditioned on the clean blocks before it. Many autoregressive video models
train or sample with context that is not fully clean, for stability or for
pipelining \cite{chen2024diffusion,sandai2025magi,valevski2025diffusion}. For
simplicity, the scheme we analyze conditions on clean frames: the true frames
in training and its own finished frames at inference.

\paragraph{Compute.}
We count inference compute in network evaluations, $T$ for the joint sampler
and $H \cdot k$ for AR. When $T \ge H \cdot k$, the joint sampler runs at least
as many evaluations in sequence as the AR sampler, and each of them updates
all $H$ frames, whereas an AR evaluation updates one. At such budgets the joint sampler does not lack computation. If AR still does
better, we attribute the difference to what each evaluation is trained to
predict (\cref{sec:targets}).

\subsection{Training targets of the two schemes}
\label{sec:targets}

\paragraph{Frame transitions.}
Suppose that $c$ determines the clean video $y(c)$, and that each frame
follows from the frames before it by a small amount of computation. Frame $i$ is then a function
$y^i = F_i(y^{<i}, c)$ of the conditioning and the earlier frames, and each
transition $F_i$ advances the derivation by a bounded amount. For example, a Sudoku video has this form if it fills in each digit as a solver deduces it, and so does a
video of a physical process in which each event sets up the next. A Sudoku
video that fills in the cells in a random order does not, since a cell picked
at random can require solving most of the puzzle first. Game of Life, where
each frame applies the rule once, and our puzzle trajectories, where each
frame applies one round of a solving technique (\cref{sec:setup}), both have
this form.

\paragraph{Joint denoising steps.}
Since $\hat y = x_s - s\, f_\theta$, the velocity and the clean estimate
determine each other, and training $f_\theta$ at level $s$ is the same as
training $\hat y$ to equal $y(c)$, with the squared error divided by $s^2$
(Proposition~\ref{prop:targets}, Appendix~\ref{sec:appendix_theory}). At every
noise level, the target of a joint denoising step is the finished video, and
the network has one evaluation to produce it. At high noise, where the input
shows little of the video, producing frame $i$ means composing $F_1, \dots, F_i$ within that evaluation.

Such a step also has no finished frames to build on, because all frames
in its input carry the same noise level. No training input has earlier frames
clean and later ones noisy, so no step is trained to continue a computation
that an earlier step began. A network that fits the target exactly at one
noise level can read off $y(c)$ from that evaluation at constant extra depth. It must then be deep enough to compute $y(c)$ in that evaluation, and
further steps refine an answer already determined. Diaz Chao et
al.~\cite{diazchao2026seriality} prove this for an exact score. A trained network only
approximates this target, so \cref{sec:results_joint} tests whether its steps build on one another.

\paragraph{Autoregressive frames.}
At frame $i$, the AR network receives the clean frames $y^{<i}$, so by the
same identity its training target is $y^i$, a single application of $F_i$.
Each AR evaluation starts from frames that earlier evaluations completed, so
the serial depth that the AR sampler can use grows with the length of the
derivation.

\paragraph{Formal comparison.}
On a computationally universal cellular automaton such as Game of Life, a
network of fixed depth
realizes the AR target and emits $t$ generations in $t$ frames. Under an
average-case hardness assumption (Appendix~\ref{sec:appendix_theory}), there
are boards on which a joint sampler with a fixed number of steps predicts a
cell of a late generation no better than a constant guess, at its first
evaluation from pure noise and at every later step
(Proposition~\ref{prop:separation}). The argument for AR
generation follows the chain-of-thought constructions for decoder-only
transformers \cite{li2024chain,merrill2024expressive}, with one frame in place
of each emitted symbol. \Cref{sec:results} tests this account on trained models, including controls that alter the intermediate frames of the
training videos.

%% file: sec/4_setup.tex
\section{Experimental Setup}
\label{sec:setup}

\begin{figure*}[t]
  \centering
  \includegraphics[width=\textwidth]{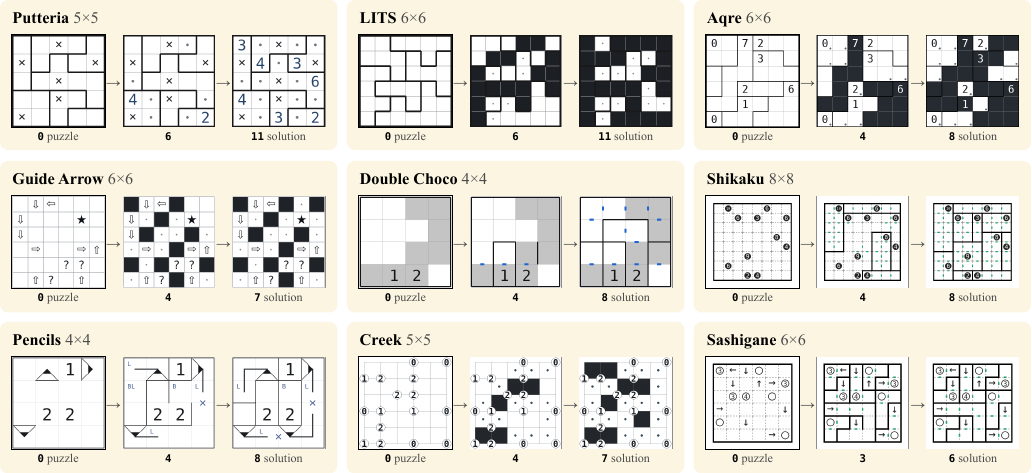}
  \caption{\textbf{Puzzle games from the data pipeline.} The puzzle, an
    intermediate frame and the solution of one solver trajectory for each game
    we compare, except Akari, which \cref{fig:overview} shows.
    Appendix~\ref{sec:appendix_dataset} states each game's rules and shows
    every frame.}
  \label{fig:games}
\end{figure*}

\paragraph{Tasks.}
All tasks come from one pipeline (\cref{fig:overview}), which generates
puzzles, solves them by documented techniques, renders every intermediate
state, and decodes frames back to discrete states for scoring. It produces
videos for 50 puzzle games; \cref{fig:games} shows nine and
\cref{fig:games_all} all 50.
Our first task, Game of Life (GoL), applies Conway's rule B3/S23 on $10\times10$ boards, with all cells outside the board dead. The model receives the initial board
and generates the next $H \in \{2, 5, 7, 10\}$ generations, one per frame. We also compare the schemes on the puzzle games Akari,
Aqre, Creek, Double Choco, Guide Arrow, LITS, Pencils, Putteria, Sashigane and
Shikaku.
Each game uses puzzles of one board size, between $4\times4$ and $8\times8$,
so longer trajectories come from puzzles that need more rounds of deduction.
Each frame of a training trajectory records one round of a single solving
technique and, in games with cues, draws a visual cue for that technique
(Appendix~\ref{sec:appendix_dataset}). We use instances that these techniques
solve without guessing, so no trajectory has to undo a frame. Test trajectories have 2 to 20 future frames, rendered at $384\times384$ pixels.

\paragraph{Generation schemes.}
Direct prediction is trained on the initial and final frames and generates
the answer frame alone. Joint and AR generation train on the same
trajectories. Joint generation denoises all frames of a trajectory together
and is given the reference trajectory's length, which on the puzzle games it
would otherwise have to predict. AR generation produces one frame at a
time, conditioned on the most recent frame. Since every frame
shows the full board, this is the AR sampler of \cref{sec:formulation} with
its context cut to the last frame. Direct and joint
generation use 40 denoising steps and AR uses 5 per frame. On GoL, AR
generates exactly $H$ frames; on the puzzle games it stops at the first
frame that leaves the decoded state unchanged.

\paragraph{Models and training.}
For every scheme, we fine-tune LingBot-Video 1.3B \cite{ma2026scaling} with rank-256 LoRA adapters under
the flow-matching objective, and we repeat the GoL study on Wan2.2-TI2V-5B
\cite{wan2025wan} with the same recipe (Appendix~\ref{sec:appendix_cost}). Each task has 1,000
training puzzles. In the comparison across
puzzle games, every model trains until it solves at least 90\% of a
100-puzzle training subset, for at most 100k updates
(Appendix~\ref{sec:appendix_puzzles}). Joint
updates cover whole trajectories and direct or AR updates cover single target
frames, so joint models see three to five times as many target tokens per
update as AR models (Appendix~\ref{sec:appendix_cost}).

\paragraph{Evaluation.}
An instance counts as solved when the last generated frame decodes exactly
to the solution state. Each model's checkpoint is selected on validation
puzzles. Every scheme is tested on the same 1,000 held-out puzzles per task.
\Cref{fig:puzzle_length} uses the 4,000 test puzzles of Akari and Putteria, and \cref{tab:removed_frames} those of Akari.

%% file: sec/5_results.tex
\section{Results}
\label{sec:results}

We first compare the schemes on Game of Life (\cref{sec:results_gol}) and
examine how the joint models use their denoising steps there
(\cref{sec:results_joint}). We then turn to the puzzle games
(\cref{sec:results_puzzles}) and to controls that alter the intermediate
frames of the training videos (\cref{sec:results_controls}).

\begin{table}[t]
  \centering
  \small
  \input{tables/gol_results/gol_results.tex}
  \caption{\textbf{Game of Life.} Final-state solve rate (\%) against the
    horizon $H$. Values below 10\% are grey.}
  \label{tab:gol}
\end{table}

\begin{figure}[t]
  \centering
  \includegraphics[width=\columnwidth]{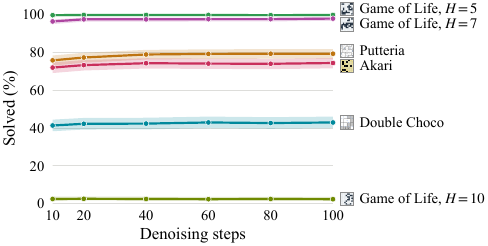}
  \caption{\textbf{Denoising steps.} Final-state solve rate of the LingBot
    joint models against the number of denoising steps. Each line is one
    trained model. Bands show 95\% intervals.}
  \label{fig:step_sweep}
\end{figure}

\subsection{Game of Life}
\label{sec:results_gol}

On Game of Life (\cref{tab:gol}), direct prediction fails beyond $H=2$. Joint generation, which also trains on the
generations in between, gets further, but it drops from at least 97\% at $H=7$
to about 3\% at $H=10$. AR shows no such limit over these horizons and solves
at least 97\% at every one. At $H=10$, AR passes 95\% of validation puzzles
within 5k training updates on LingBot and 7.5k on Wan, whereas the joint
models stay below 5\% through 20k updates. The two backbones agree at every
horizon.

More denoising steps do not move this limit. \Cref{fig:step_sweep} samples the
same joint models with 10 to 100 steps, on Game of Life and on three puzzle
games. Past 40 steps no rate moves by more than 0.6 points. At $H=10$ and 100
steps, the joint model runs twice as many network evaluations in sequence as
AR uses for the whole rollout, and it still solves under 3\% of puzzles.

To measure how many generations one forward pass can compute, we train small
transformers of different depths from scratch on Game of Life cell states
(Appendix~\ref{sec:appendix_depth}). A network with up to four layers predicts one generation per layer on at
least 90\% of test boards, and no network we trained predicts more than five.
Chaining passes, as in block-autoregressive generation, reaches generation 12.

\begin{table}[t]
  \centering
  \small
  \input{tables/gol_frame_edits/gol_frame_edits.tex}
  \caption{\textbf{Edits to a pinned frame.} Joint models at 40 steps, with one
    generation pinned during sampling. Previous and Next give the puzzles
    (\%) whose generation just before or just after the pinned one is correct
    (generations 5 and 7 at $H = 7$, 3 and 5 at $H = 5$). Flipping cells of
    the pinned board changes, under the rules, the next state of some cells,
    and Follows edit gives the share (\%) of these cells that take this new
    state in the next generation.}
    \label{tab:joint_edits}
\end{table}

\begin{table}[t]
  \centering
  \small
  \input{tables/gol_h10_pins/gol_h10_pins.tex}
  \caption{\textbf{True boards pinned at $H = 10$.} The LingBot joint model
    of \cref{tab:gol}. Puzzles (\%) with a correct generation 6 to 10, by
    which true boards are pinned.}
    \label{tab:h10_pins}
\end{table}

\begin{figure*}[t]
  \centering
  \includegraphics[width=\textwidth]{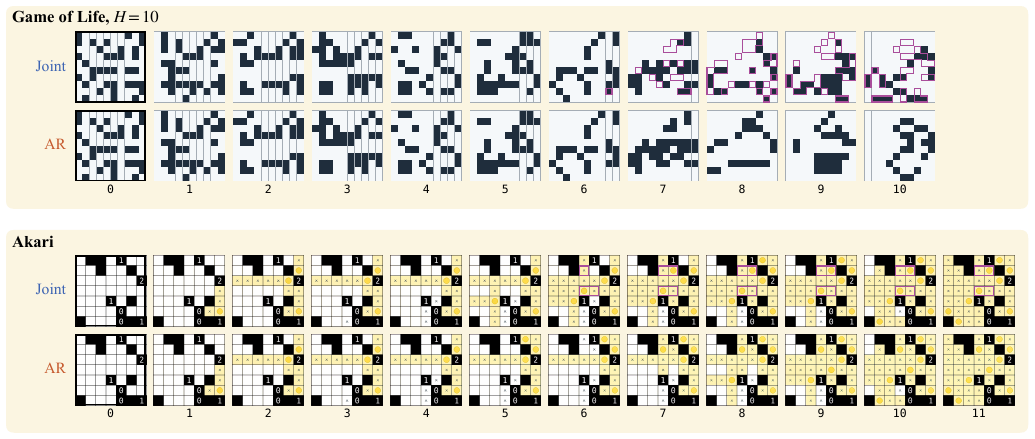}
  \caption{\textbf{Generated videos.} Top, the LingBot joint and AR models
    of \cref{tab:gol} on a Game of Life test board at $H = 10$. Bottom, the
    Akari models of \cref{tab:controls} trained on the original trajectories,
    on an Akari test puzzle. Frame~0 is the given input, and purple outlines mark
    wrong cells.}
  \label{fig:rollouts}
\end{figure*}

\subsection{Denoising in joint generation}
\label{sec:results_joint}

\Cref{sec:targets} predicts that joint denoising steps refine one answer and
do not build on one another. To test this, we decode the
clean-video estimate $\hat y = x_s - s\, f_\theta$ at every step of
the LingBot joint models, as Wang et al.~\cite{wang2026demystifying} do.
On the median solved $H=7$ puzzle, the last
frame of the estimate first matches the final output after 6 of the 40 steps, at
noise level $s \approx 0.95$. When we change the schedule to place between 4
and 28 of the 40 steps above $s = 0.92$, the match comes after 3 to 22 steps,
but always near $s = 0.95$ (Appendix~\ref{sec:appendix_joint}). The answer is
thus fixed by the noise level, not by the number of steps taken.

With 4 of the 40 steps above $s = 0.92$, the median puzzle's answer is fixed
after three evaluations, so by the argument of \cref{sec:targets} the network computes the seventh generation within them. A network of fixed depth can compute
only a limited number of generations in three evaluations
(\cref{sec:results_gol}), so a long enough video would go wrong partway through. At $H=10$, the joint model
generates a correct fifth generation for 97.8\% of puzzles but a correct
seventh generation for only 17.0\% (\cref{tab:h10_pins}; \cref{fig:rollouts}, top). From generation 7 on, at most 18.3\% of the model's frames are the rule
successor of the frame before.

If the joint model computed each frame from the previous one, an edit to one
frame would carry over to the next. We test this by pinning generation 6 of the
$H=7$ model or generation 4 of the $H=5$ model during sampling
(\cref{tab:joint_edits}). At every step, that frame is replaced by an edited
board noised to the current level (Appendix~\ref{sec:appendix_joint}). The
edit is the true board, or the true board with 8 or 32 cells flipped. Flipped cells make the video unlike any training video, and fewer of the frames next to the pin are correct (columns Previous and Next). Yet with 8 cells flipped, the frame after the pin still shows the true next generation on about 77\% of
puzzles, ignoring the edit. Where the flipped cells change the next state of a cell,
the frame after the pin shows that new state in at most 4.9\% of cases
(column Follows edit), whereas a model that derived each frame from the
previous one would show it every time.

A second test, at $H = 10$, pins true boards only, so the pins come from a valid trajectory (\cref{tab:h10_pins}). If the model applied the rule to the
previous frame, pinning the true board just before some generation $r$ should be enough to get generation $r$ right.
Pinning that board raises generation $r$ by at most 6.3 points, whereas
pinning the boards after it raises generation $r$ by up to 70.8 points. Both
tests indicate that the joint model does not compute a frame by applying the
rule to the one before it.

\subsection{Puzzle games}
\label{sec:results_puzzles}

\begin{table}[t]
  \centering
  \small
  \setlength{\tabcolsep}{2.4pt}
  \input{tables/puzzle_games/puzzle_games.tex}
  \caption{\textbf{Puzzle games.} Final-state solve rate (\%) with 95\%
    intervals. Short and Long,
    in points, cover the third of the puzzles with the shortest reference
    trajectories and the third with the longest. The mean
    weights the games equally. Best per game in bold.}
  \label{tab:puzzles}
\end{table}

\begin{figure}[t]
  \centering
  \includegraphics[width=\columnwidth]{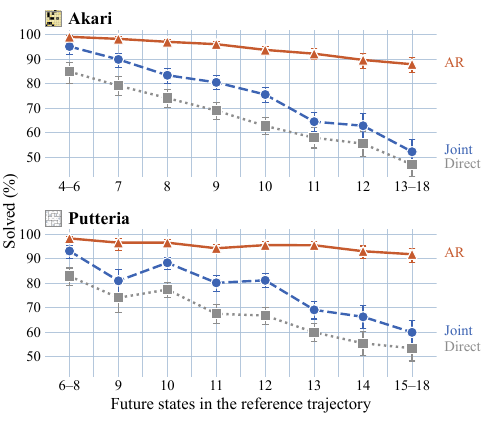}
  \caption{\textbf{Akari and Putteria by trajectory length.} Final-state solve
    rate on all 4,000 test puzzles of each game, by the number of future
    states in the reference trajectory, in groups of at least 200 puzzles.
    Bars show 95\% intervals.}
  \label{fig:puzzle_length}
\end{figure}

The puzzle games add the choice of what to deduce in each frame. AR solves more puzzles than joint generation on nine of the ten games, and significantly more on six of them (\cref{tab:puzzles}). Its mean lead is 8.7 points, and it uses 35 to 62 network evaluations per puzzle on
average, against 40 for joint generation. More denoising steps do not close this
gap (\cref{fig:step_sweep}), even at 100 steps, more than AR uses on any game.
\Cref{fig:rollouts} (bottom) shows an Akari puzzle that only AR solves.

The gap grows with the length of the solution. From the third of each game's test
puzzles with the shortest reference trajectories to the third with the
longest, AR's lead over joint generation grows by 10.3
points on average (\cref{tab:puzzles}). \Cref{fig:puzzle_length} shows this
on all 4,000 test puzzles of Akari and Putteria. AR solves at least 88\% of
puzzles at every length. Joint generation solves more than 93\% of the
shortest puzzles, against 52\% and 60\% of the longest Akari and Putteria
puzzles. Joint generation stays slightly ahead of direct prediction on average, but that margin does not grow with length.

\subsection{Trajectory controls}
\label{sec:results_controls}

\begin{table}[t]
  \centering
  \small
  \setlength{\tabcolsep}{4pt}
  \input{tables/akari_controls/akari_controls.tex}
  \caption{\textbf{Akari trajectory controls.} Final-state solve rate (\%)
    at 20k updates, with 95\% intervals.
    Each entry is a separately trained model; the copy and noise controls have
    no AR model.}
  \label{tab:controls}
\end{table}

To test how each scheme uses the intermediate frames, we
retrain the Akari joint and AR models on altered trajectories, with the same
puzzles and recipe, and compare them at 20k updates (\cref{tab:controls}).
In the original trajectories, each frame places bulbs or marks cells that cannot contain a bulb.

If a model computes each frame from the frames before it, its accuracy should
depend on their order. In the shuffled control, the intermediate frames are
permuted and the first and last frames stay in place. AR falls from 93.4\% to
10.7\%, and joint generation goes from 71.6\% to 74.6\%. The bulb control
keeps only the frames that place bulbs, in solver order and without cues, and
its random counterpart places the same bulbs in a random order over the same
number of frames, ending on the same board. AR solves 49.6 points more puzzles
in solver order than in random order, while joint generation solves only 8.0 more.
AR depends far more on the order and content of frames, as \cref{sec:targets} predicts.

We perform two further controls to test whether joint generation uses the intermediate frames at all. In both, the training videos keep their original length but show no intermediate states. One repeats the input and then the solution, and the other shows
Gaussian noise and then the solution. Joint models trained on them solve
58.6\% and 56.8\%, below direct prediction at 66.3\%, against 71.6\% on the
original trajectories. The intermediate frames therefore
help joint generation, but since shuffling them does not hurt it, they seem to
make the solution easier to predict rather than serve as steps computed in
order.

Finally, we return to the bulb control to test whether AR uses the frames that only rule cells out. The bulb trajectories drop these frames, along with the cues, and on them AR's lead shrinks to 4.7 points. Compared with the
original trajectories, AR loses more on puzzles whose bulb trajectory drops
more frames, up to 23.6 points when five or more are dropped
(\cref{tab:removed_frames} in the appendix). AR appears to rely on the
deductions that the dropped frames record.

%% file: tables/gol_results/gol_results.tex
\setlength{\tabcolsep}{2.4pt}
\begin{tabular}{@{}l!{\hspace{1pt}}w{c}{2.0em}w{c}{2.0em}w{c}{2.0em}w{c}{2.0em}w{c}{2.0em}w{c}{2.0em}w{c}{2.0em}w{c}{2.0em}@{}}
\toprule
 & \multicolumn{4}{c}{LingBot-Video 1.3B} & \multicolumn{4}{c}{Wan2.2 5B} \\
\cmidrule(lr){2-5}\cmidrule(l){6-9}
$H$ & 2 & 5 & 7 & 10 & 2 & 5 & 7 & 10 \\
\midrule
\markdirect\,Direct & 99.5 & \textcolor{pencillight}{0.0} & \textcolor{pencillight}{0.0} & \textcolor{pencillight}{0.0} & 99.1 & \textcolor{pencillight}{0.0} & \textcolor{pencillight}{0.0} & \textcolor{pencillight}{0.4} \\
\markjoint\,Joint & 99.4 & 99.5 & 97.2 & \textcolor{pencillight}{2.6} & 98.4 & 98.6 & 97.8 & \textcolor{pencillight}{3.5} \\
\markar\,AR & 99.8 & 99.7 & 99.5 & 99.9 & 97.2 & 97.2 & 98.6 & 98.8 \\
\bottomrule
\end{tabular}

%% file: tables/gol_frame_edits/gol_frame_edits.tex
\begin{tabular}{@{}lccc@{}}
\toprule
Pinned frame & Previous & Next & Follows edit \\
\midrule
\multicolumn{4}{@{}l}{\markjoint\,\emph{$H = 7$, generation 6}} \\
Not pinned & 100.0 & 97.2 & -- \\
True board & 100.0 & 98.0 & -- \\
8 cells flipped & 87.6 & 77.8 & 1.5 \\
32 cells flipped & 27.6 & 16.6 & 4.9 \\
\midrule
\multicolumn{4}{@{}l}{\markjoint\,\emph{$H = 5$, generation 4}} \\
Not pinned & 100.0 & 99.5 & -- \\
True board & 100.0 & 99.5 & -- \\
8 cells flipped & 98.8 & 77.1 & 1.4 \\
32 cells flipped & 64.3 & 19.9 & 3.7 \\
\bottomrule
\end{tabular}

%% file: tables/gol_h10_pins/gol_h10_pins.tex
\setlength{\tabcolsep}{5pt}
\begin{tabular}{@{}lccccc@{}}
\toprule
\markjoint\,$H = 10$ & \multicolumn{5}{c}{Generation read} \\
\cmidrule(l){2-6}
True boards pinned & 6 & 7 & 8 & 9 & 10 \\
\midrule
Not pinned & 72.4 & 17.0 & 4.1 & 2.7 & 2.6 \\
Previous only & 73.5 & 19.0 & 7.0 & 6.5 & 8.9 \\
All previous & 73.4 & 19.2 & 7.5 & 11.5 & 39.2 \\
All following & 98.9 & 87.8 & 42.8 & 12.6 & -- \\
All others & 98.9 & 91.9 & 79.7 & 74.5 & 39.2 \\
\bottomrule
\end{tabular}

%% file: tables/puzzle_games/puzzle_games.tex
\begin{tabular}{@{}lcccrr@{}}
\toprule
 & & & & \multicolumn{2}{c@{}}{AR $-$ joint} \\
\cmidrule(l){5-6}
Game & \markdirect\,Direct & \markjoint\,Joint & \markar\,AR & Short & Long \\
\midrule
Akari & 66.3\pmci{3.0} & 74.1\pmci{2.9} & \textbf{93.4}\pmci{1.8} & $+$9.5 & $+$30.1 \\
Aqre & 72.1\pmci{2.9} & 78.7\pmci{2.7} & \textbf{81.8}\pmci{2.6} & $-$2.4 & $+$9.4 \\
Creek & 88.8\pmci{2.2} & 80.3\pmci{2.6} & \textbf{92.0}\pmci{1.9} & $+$5.2 & $+$21.4 \\
Double Choco & 36.8\pmci{3.1} & 42.3\pmci{3.1} & \textbf{52.8}\pmci{3.1} & $+$4.6 & $+$21.0 \\
Guide Arrow & 88.8\pmci{2.2} & 87.1\pmci{2.3} & \textbf{94.0}\pmci{1.7} & $+$3.9 & $+$11.3 \\
LITS & 55.5\pmci{3.1} & 44.9\pmci{3.1} & \textbf{59.8}\pmci{3.1} & $+$10.1 & $+$12.5 \\
Pencils & 78.3\pmci{2.7} & 87.1\pmci{2.3} & \textbf{90.0}\pmci{2.1} & $+$1.3 & $+$3.2 \\
Putteria & 68.7\pmci{3.0} & 78.7\pmci{2.7} & \textbf{95.8}\pmci{1.5} & $+$7.8 & $+$27.9 \\
Sashigane & 57.7\pmci{3.1} & 64.3\pmci{3.1} & \textbf{66.2}\pmci{3.0} & $-$0.5 & $+$5.7 \\
Shikaku & 37.1\pmci{3.1} & \textbf{40.6}\pmci{3.1} & 39.3\pmci{3.1} & $-$3.2 & $-$3.1 \\
\midrule
Mean & 65.0 & 67.8 & \textbf{76.5} & $+$3.6 & $+$13.9 \\
\bottomrule
\end{tabular}

%% file: tables/akari_controls/akari_controls.tex
\begin{tabular}{@{}lcc@{}}
\toprule
Training trajectory & \markjoint\,Joint & \markar\,AR \\
\midrule
Original (deductions with cues) & 71.6\pmci{2.9} & 93.4\pmci{1.8} \\
Original frames, shuffled & 74.6\pmci{2.8} & 10.7\pmci{2.1} \\
Bulb frames only, solver order & 79.4\pmci{2.7} & 84.1\pmci{2.4} \\
Same bulbs, random order & 71.4\pmci{2.9} & 34.5\pmci{3.1} \\
Input copies, then solution copies & 58.6\pmci{3.1} & -- \\
Gaussian noise, then solution & 56.8\pmci{3.1} & -- \\
\midrule
\markdirect\,Direct prediction & \multicolumn{2}{c}{66.3\pmci{3.0}} \\
\bottomrule
\end{tabular}

%% file: sec/6_conclusion.tex
\section{Conclusion}
\label{sec:conclusion}

The frames of a generated video are commonly taken to be the steps of a
solution. A model that denoises the whole clip jointly does not compute them in
that order. In joint training, each denoising step
is trained toward the complete solution, so added steps sharpen a single
answer. An autoregressive model conditions each block of frames on the blocks already generated, and so builds on their computation. With backbones and training data held fixed, the
two schemes differ as this account predicts. Joint generation fails at the longest Game of Life horizon even
with more denoising steps. On the puzzle
games, the lead of autoregressive over joint generation grows as derivations
get longer, while the margin of joint generation over direct prediction does
not. Video models used to solve problems should
therefore generate the derivation in order, and each block should
be small enough that its evaluations can compute the deductions it contains.

%% file: sec/acknowledgments.tex
\section*{Acknowledgments}

Pablo Acuaviva, Aram Davtyan and Sebastian Stapf were supported by SNSF Grant
10001278.

%% file: sec/7_llm_statement.tex
\section*{LLM Usage Statement}
\label{sec:llm_statement}

We used LLM-based coding assistants (Claude Code and Codex) to help write the
code, run and analyze the experiments, draw the figures, and generate the
dataset's puzzles within a harness built by the authors, to draft and edit
the text, to check cited claims against their sources, and to give feedback
on drafts. The authors designed the study and checked every result, claim and
citation.\par

%% file: sec/X_suppl.tex
\clearpage
\setcounter{page}{1}
\renewcommand{\thepage}{S\arabic{page}}
\maketitlesupplementary
\setcounter{section}{0}
\renewcommand{\thesection}{\Alph{section}}
\renewcommand{\theHsection}{appendix.\Alph{section}}

\section{Serial depth of joint and autoregressive samplers}
\label{sec:appendix_theory}

Section~\ref{sec:formulation} gives the intuition for why joint and autoregressive
(AR) generation differ in how deep a computation they can carry out. In this appendix we
make this argument formal. Our analysis builds on Diaz Chao et al.~\cite{diazchao2026seriality},
who prove that denoising adds no serial depth beyond that of the network when
the dynamics are deterministic and the score is exact. Here the dynamics do not need to be
deterministic and the network does not need to be exact. The results, with the assumptions needed, are listed in \cref{tab:results}.

\begin{table}[h]
  \centering
  \small
  \begin{tabular}{@{}>{\raggedright\arraybackslash}p{0.27\columnwidth}p{0.67\columnwidth}@{}}
    \toprule
    Assumption & Result \\
    \midrule
    Any network
      & Every denoising step, including the first from pure noise, is trained to
        output the whole solution at once (\cref{prop:targets}). \\
    \addlinespace[2pt]
    Fixed number of denoising steps
      & Network depth adds up across steps. A joint sampler cannot compute a quantity
        that needs more depth than its steps provide, and an AR sampler needs only the depth of one state
        given the earlier ones (\cref{prop:separation}). \\
    \addlinespace[2pt]
    Any number of denoising steps
      & A joint sampler reaches such a quantity only if the mean of its output moves
        away from its first-step estimate (\cref{prop:separation}). \\
    \addlinespace[2pt]
    Network exact for some distribution, small steps
      & The mean stays at the first-step estimate, and later steps add spread around
        it (\cref{prop:exact}). \\
    \bottomrule
  \end{tabular}
  \caption{\textbf{Main results of this appendix} and the assumption under which each
    holds.}
  \label{tab:results}
\end{table}

\subsection{Setting}

\enlargethispage{-2\baselineskip}
\paragraph{Processes.}
We model a video as a \emph{process}, a random sequence of $H$ states
$Y = (Y^1, \dots, Y^H)$. Each state is a frame, a vector $Y^i \in [0, 1]^M$ of $M$ pixel
or latent values scaled to $[0, 1]$, so $Y$ has $N = HM$ coordinates. We write $Y^i_j$
for coordinate $j$ of state $i$, one pixel of one frame. The video is generated from a
conditioning $c$ drawn from a distribution $\mu$, and $p(y \mid c)$ is the distribution
of $Y$ given $c$. In an image-to-video model, $c$ is the first frame and the text
prompt. In our tasks, it is the rendered initial board or puzzle. By the chain rule,
$p(y \mid c) = \prod_{i} p(y^i \mid y^{<i}, c)$, and we call
$p(y^i \mid y^{<i}, c)$ the \emph{transition} into state $i$.

A process is \emph{deterministic} when $c$ determines $Y$. In this case $Y = y(c)$ for a
function $y$, and each transition is a function $y^i = F_i(y^{<i}, c)$. Our Game of Life
and puzzle videos are deterministic. In Game of Life, $F_i$ is one update of the board,
and in a puzzle it is one \emph{deduction}. Natural videos are in general not
deterministic.

\paragraph{Training.}
Training follows rectified flow \cite{liu2023flow}. The noise level $s$ goes from clean
data at $s = 0$ to pure noise at $s = 1$, and a \emph{training input} is the video with
noise added,
\begin{equation}
  x(s) = (1 - s)\, Y + s\, \varepsilon,
  \qquad \varepsilon \sim \mathcal{N}(0, I),
  \label{eq:train}
\end{equation}
with the same noise level on all states. The network $f(x, s, c)$ predicts the velocity
$u = \varepsilon - Y$ and is trained with the loss
$L_s(f) = \mathbb{E}\, \| f(x(s), s, c) - u \|_2^2$. The network's prediction of the
clean video is the \emph{clean estimate} $\hat y(x, s, c) = x - s f(x, s, c)$.

\enlargethispage{-2\baselineskip}
\paragraph{Samplers.}
A \emph{joint sampler} denoises all states together. It starts from pure noise
$\hat x_0 = \varepsilon$ and takes $T$ denoising steps at noise levels
$1 = s_0 > s_1 > \dots > s_T = 0$. Each step is one evaluation (one forward pass) of the
network. At step $t$, the network returns the clean estimate
$\hat y_t = \hat y(\hat x_t, s_t, c)$, clipped to $[0, 1]$. The Euler update
$\hat x_{t+1} = \hat x_t - (s_t - s_{t+1})\, (\hat x_t - \hat y_t) / s_t$ then moves the
\emph{iterate} $\hat x_t$ along a straight line toward this estimate (without the
clipping, this is the step $-(s_t - s_{t+1})\, f(\hat x_t, s_t, c)$). Since $s_T = 0$,
the output of the sampler is the last estimate $\hat y_{T-1}$. We call $\hat y_0$, the
estimate made from pure noise, the \emph{first-step estimate}. Unrolling the updates
from $\hat x_0 = \varepsilon$ gives, for $1 \leq t < T$,
\begin{equation}
  \hat x_t = (1 - s_t)\, \bar y_t + s_t\, \varepsilon,
  \qquad
  \bar y_t = \sum_{\tau < t} w_{t\tau}\, \hat y_\tau ,
  \label{eq:iterate}
\end{equation}
with weights
$w_{t\tau} = \frac{s_t}{1 - s_t} (s_{\tau+1}^{-1} - s_\tau^{-1}) \geq 0$ that sum
to one. An iterate has the same form as a training input (\ref{eq:train}), but with
$\bar y_t$, a weighted average of the network's earlier estimates, in the place of the
true $Y$ (\cref{fig:inputs}).

An \emph{AR sampler} generates one state at a time. To generate state $i$, it denoises
that state alone from pure noise, conditioned on the clean states it has already
generated.

\subsection{Training inputs and sampler iterates}
\label{sec:inputs}

\begin{proposition}[Every evaluation predicts the whole process]
\label{prop:targets}
For any network $f$ and level $s \in (0, 1]$, on every training input,
\[
  f(x(s), s, c) - u = \frac{Y - \hat y(x(s), s, c)}{s}.
\]
Hence $L_s(f) = \mathbb{E}\, \| \hat y(x(s), s, c) - Y \|_2^2 \, / \, s^2$, and the
best clean estimate is the posterior mean $\mathbb{E}[Y \mid x(s), c]$. For a
deterministic process this is $y(c)$ at every level.
\end{proposition}

\begin{proof}
\Cref{eq:train} gives $u = (x(s) - Y)/s$, and the definition gives
$f = (x(s) - \hat y)/s$. A squared error is smallest at the conditional mean.
\end{proof}

\paragraph{Intuition.}
{\itshape In training, the network receives the true video with noise added and is asked for the
clean video. At every noise level the target is the whole video, so even the first step,
which sees only noise and $c$, is trained to output all the frames at once. An AR network
is asked for one frame, given the true frames before it.\par}

At pure noise, the best joint estimate of state $i$ is $\mathbb{E}[Y^i \mid c]$ and the
best AR estimate is $\mathbb{E}[Y^i \mid y^{<i}, c]$. On a deterministic process, the AR
estimate is one application of $F_i$, and the joint estimate is the composition of
$F_1, \dots, F_i$.

\begin{figure}[t]
  \centering
  \includegraphics[width=\columnwidth]{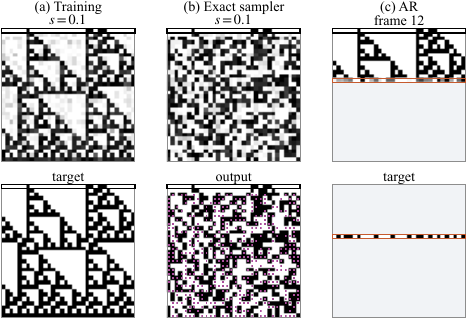}
  \caption{\textbf{Network inputs in training and in sampling.} One binary video, Rule 60
    on a ring of 32 cells, with one frame per row and the first row $c$ outlined. The top
    row shows the network's input and the bottom row the target or the output. (a) Training sees the true
    video plus noise. (b) A joint sampler sees its own estimates. This one is exact
    (\cref{prop:exact}) for a distribution that gets frame 1 right and makes every later
    cell a fair coin, so it ends on a random video, with wrong cells in purple. (c) AR sees the true
    earlier frames and one noisy frame, in orange.}
  \label{fig:inputs}
\end{figure}

\enlargethispage{-2\baselineskip}
A training input $x(s)$ is built from the true video $Y$, so at low noise it nearly
shows the answer. A sampler iterate $\hat x_t$ is built from $\bar y_t$, the average of
the network's earlier estimates (\cref{fig:inputs}). When these estimates are wrong or uncertain,
the iterate does not look like a training input. This mismatch between training and
sampling inputs is the exposure bias of diffusion models \cite{ning2023input}. In a
joint sampler, the early estimates are poor whenever a state needs more depth than the
steps run so far provide (\cref{sec:depth}). An AR network only has to compute one
transition from the earlier states. If these states are right, each state starts from
an input built from the true video, as in training.

\subsection{Depth}
\label{sec:depth}

We measure what a sampler can compute by its \emph{depth}, the number of layers that run
one after another. One evaluation of the network has depth $D$. One Euler update,
including the clipping, takes a few arithmetic operations, and we write $D'$ for their
depth. Depths add up when one map runs after another. For a fixed draw of the noise, a
joint sampler with $T$ steps is a single network of depth $T (D + D')$ whose only
input is $c$. The noise adds no depth, since once drawn it is a constant input.

Hardness results state how the required depth grows with the size $n$ of the problem,
for example the number of cells on the board. They hold for networks whose size is
polynomial in $n$. A network reads all $N = HM$ coordinates of the video, so $N$ also
grows at most polynomially in $n$. We say that a quantity $z(c) \in [0, 1]$ is
\emph{$\delta$-hard for depth $d$} if every map $\psi$ from $c$ to $[0, 1]$ of depth at
most $d$ and polynomial size satisfies
$| \operatorname{Cov}_\mu(\psi(c), z(c)) | \leq \delta$, with the covariance taken over
$c \sim \mu$. The maps $\psi$ are the networks or circuits of each example below. When
$\delta$ is small, the output of any such map is almost uncorrelated with $z$, so it
does little better than a constant guess.

\enlargethispage{-2\baselineskip}
We state \cref{prop:separation} for one pixel, coordinate $j$ of state $i$. An example
is a cell of the last frame of \cref{fig:inputs}, which is the XOR of all cells of the
first row $c$ (see the Rule 60 example below). Let $z(c) = \mathbb{E}[Y^i_j \mid c]$ be
the mean of the true pixel given $c$. On a deterministic process, $z(c)$ is the true
pixel itself. A joint sampler predicts this pixel as $\hat y^i_{t,j}$ at step $t$. The
prediction lies in $[0, 1]$ and depends on the sampling noise. We write
$\mathbb{E}[\,\cdot \mid c]$ for the average over this noise at a given $c$, and
$\| \cdot \|_\mu$ for the root mean square over $c \sim \mu$.

\begin{proposition}[Serial depth]
\label{prop:separation}
\begin{enumerate}[label=(\roman*),nosep,leftmargin=*]
  \item Consider an AR sampler with any number of steps per state. Suppose that, given
    the true earlier states, it draws each state $i$ within $\gamma_i$ of the transition
    in total variation, on average over $c$ and those states. Then its output at the
    pixel, averaged over its noise, is within $\gamma_1 + \dots + \gamma_i$ of $z$ in
    mean square over $c$. This bound does not depend on the depth needed to compute
    $z$. On a deterministic process whose transitions $F_i$ take depth $D$, a network of
    depth $D + O(1)$ that outputs $F_i$ gives $\gamma_i = 0$ with one step per state.
  \item Consider a joint sampler with any $T$, and a step $t < T$ that is at most
    polynomial in $n$. If $z$ is $\delta$-hard for depth $(t + 1)(D + D')$, then
    \[
      \| \mathbb{E}[\hat y^i_{t,j} \mid c] - z \|_\mu^2 \geq \operatorname{Var}_\mu(z) - 2 \delta.
    \]
    A constant guess, the mean of $z$, has squared error $\operatorname{Var}_\mu(z)$.
    For small $\delta$, the estimate at step $t$ does no better than this guess, even
    when averaged over the noise.
\end{enumerate}
\end{proposition}

\begin{proof}
(i) Let $Q_k$ draw the first $k$ states from $p$ and the rest from the AR sampler, so
that $Q_0$ is the sampler and $Q_H = p$. The distributions $Q_{k-1}$ and $Q_k$ differ
only in how they draw state $k$, so they are at most $\gamma_k$ apart in total
variation, since drawing the later states by the same rule cannot increase the
distance. Summing over $k \leq i$, the first $i$ states of the sampler are within
$\gamma_1 + \dots + \gamma_i$ of $p$. For values in $[0, 1]$ the means then differ by
at most this much, and squaring a difference no larger than one does not increase it.
On a deterministic process the true earlier states and $c$ fix state $i$, so the AR
training target at every level is $F_i(y^{<i}, c)$ (\cref{prop:targets}). A network of
depth $D + O(1)$ can output it, and one step then draws state $i$ exactly, so $\gamma_i = 0$.

\enlargethispage{-2\baselineskip}
(ii) Fix the noise. The estimate at step $t$ comes from $t + 1$ evaluations and $t$
updates, so it is one map from $c$ to $[0, 1]$ of depth at most $(t + 1)(D + D')$. Its
size is polynomial, since $t$ is polynomial in $n$, and it is of the same kind as the
network (\cref{sec:depth}). Its covariance with $z$ is thus at
most $\delta$ in size. The noise is independent of $c$, so the same holds for the
average over the noise, $\psi = \mathbb{E}[\hat y^i_{t,j} \mid c]$.
Then
\[
  \begin{aligned}
    \mathbb{E}_\mu (\psi - z)^2
      &\geq \operatorname{Var}_\mu(\psi - z) \\
      &\geq \operatorname{Var}_\mu(z) - 2 \operatorname{Cov}_\mu(\psi, z)
      \geq \operatorname{Var}_\mu(z) - 2 \delta,
  \end{aligned}
\]
since a mean square is at least a variance, and since expanding the variance of
$\psi - z$ and dropping $\operatorname{Var}_\mu(\psi) \geq 0$ gives the second step.
Without the average over the noise the output does no better, since a mean square is
at least the square of the mean.
\end{proof}

\paragraph{Intuition.}
{\itshape Some answers need many computations in a row, each using the result of the one
before, for example a late generation of a cellular automaton. A network can carry out
only a bounded number of such computations in a row, set by its number of layers. A
joint sampler with a fixed number of steps chains a fixed number of network evaluations,
so beyond some generation it does no better than a guess. An AR sampler is given the
earlier frames, so each evaluation only has to compute one generation, and it can go as
far as there are frames.\par}

With a fixed $T$, part (ii) with $t = T - 1$ applies to the output of the sampler. When
$T$ grows with $n$, part (ii) still applies to the first-step estimate ($t = 0$), but no
longer to the output. The output can then do better only if its mean moves away from
the first-step estimate. We call this change,
$\Delta(c) = \mathbb{E}[\hat y^i_{T-1,j} - \hat y^i_{0,j} \mid c]$, the \emph{drift}. By
the triangle inequality,
\[
  \| \mathbb{E}[\hat y^i_{T-1,j} \mid c] - z \|_\mu
    \geq \| \mathbb{E}[\hat y^i_{0,j} \mid c] - z \|_\mu - \| \Delta \|_\mu ,
\]
so the mean of the output is closer to $z$ than the first-step mean by at most the size
of the drift.

In an AR sampler, an error in one state changes the input of every later state. By part
(i), the total error is at most the sum of the errors of the single states, in total
variation. AR video models are often trained
with noise on the earlier frames \cite{chen2024diffusion,valevski2025diffusion} or on
their own generated frames \cite{huang2025self}, which brings the training inputs closer
to the sampling inputs. We do not analyze this kind of training.

\enlargethispage{-2\baselineskip}
A similar argument shows that the iterates of a joint sampler leave the training
distribution (\cref{sec:inputs}). Take a deterministic process in which the pixel is a
bit, $Y^i_j = z(c)$, that is $0$ and $1$ equally often and $\delta$-hard for depth
$t (D + D') + 1$. We compare this pixel in the training input $x(s_t)$ and in the
iterate $\hat x_t$ at the same level $s_t$, and write $\rho_t = (1 - s_t)/s_t$. In the
training input, the pixel is $(1 - s_t) z$ plus $s_t$ times a standard normal draw.
Rounding it at $(1 - s_t)/2$ gives $z$ unless the draw exceeds $\rho_t / 2$ in the wrong
direction, which has probability at most $\exp(-\rho_t^2/8)$. In the iterate, for each
draw of the noise, the rounded pixel is a map $\psi$ from $c$ to $\{0, 1\}$ of depth
$t (D + D') + 1$ ($t$ steps and one comparison). Since $z$ is $1$ half the time, $\psi$
differs from $z$ with probability
$\tfrac12 - 2 \operatorname{Cov}_\mu(\psi, z) \geq \tfrac12 - 2 \delta$. The pairs
$(c, x(s_t))$ and $(c, \hat x_t)$ are thus at least
$\tfrac12 - 2\delta - \exp(-\rho_t^2/8)$ apart in total variation. At low noise,
$\rho_t$ is large and this bound is close to $\tfrac12$, so the later evaluations of a
joint sampler receive inputs that differ from the training inputs.

In the two cellular automata below, each frame sets every cell from a few neighboring
cells of the previous frame. Each transition thus takes constant depth, and part (i)
applies to AR. A cell of a later frame is hard, so part (ii) applies to a
joint sampler with a fixed $T$.

\paragraph{Rule 60.}
Let $c$ be a ring of $n$ bits, uniform on $\{0, 1\}^n$. Each frame replaces every cell
by the XOR of itself and its left neighbor. Counting $c$ as frame $0$, cell $j$ of frame
$i$ is the XOR of the cells $j - k$ of $c$ for which $\binom{i}{k}$ is odd, as in
Pascal's triangle. When $n$ is a power of two, every $\binom{n-1}{k}$ is odd by Lucas's
theorem. Every cell of frame $n - 1$ is then the parity of $c$, the XOR of all its bits
(last frame of \cref{fig:inputs}).

Consider a network with a fixed number of layers and numbers with a constant number of
bits, as in \cite{li2024chain}. At fixed noise, a joint sampler with a fixed $T$ then
computes each bit of its output with a circuit of constant depth, made of NOT gates and
of AND and OR gates that may read any number of inputs. Parity is the standard example
of a function that such circuits cannot compute. The covariance of any such circuit of
polynomial size with the parity of $c$ tends to zero as $n$ grows
\cite[Cor.~3.2]{hastad2014correlation}. The output is a fixed weighted sum of a constant
number of such circuits, one per pattern of its bits, so parity is $\delta$-hard with
$\delta \to 0$. By part (ii), for large $n$ a joint sampler with a fixed $T$ predicts
the last frame no better than a constant guess. Parity can be computed by a tree of XORs
of depth of order $\log n$, so this example only rules out a fixed $T$.

\paragraph{Game of Life.}
Any Boolean circuit can be laid out on a Game of Life board, with the input bits in the
starting pattern and the answer in one cell of a later frame
\cite{berlekamp1982winning}. A later cell can hold the answer to any problem
solvable in polynomial time. With numbers of order $\log n$ bits and the arithmetic of
Merrill and Sabharwal~\cite{merrill2023parallelism}, a transformer is computed by a
threshold circuit, whose gates output $1$ when a weighted sum of their inputs exceeds a
threshold. At fixed noise, a joint sampler with $T$ steps is such a circuit, of depth a
constant times $T (D + D')$.

Lower bounds for threshold circuits are known only at small constant depth, so here the
hardness is an assumption. We assume that, for some depth $h(n)$ that grows with $n$,
there is a problem solvable in polynomial time and a distribution of inputs on which its
answer is $0$ and $1$ equally often and $\delta$-hard with $\delta \to 0$ for threshold
circuits of polynomial size and depth $h(n)$. Merrill and Sabharwal make the weaker
assumption that some such problem has no log-space-uniform threshold circuit of
polynomial size and constant depth that is right on every input. On boards whose input
bits follow this distribution, part (ii) shows that a joint sampler does no better than
a constant guess at the answer cell unless $T$ is of order $h(n) / (D + D')$.

\subsection{Exact velocity}
\label{sec:exact}

A joint sampler with many steps can improve on its first-step estimate only through the
drift (\cref{sec:depth}). Here we compute the drift for a network that is \emph{exact}
for some distribution $q$ on $[0, 1]^N$, which may depend on $c$. By this we mean that
its clean estimate is the posterior mean of \cref{prop:targets} with $Y \sim q$, which
we call the \emph{exact estimate}. A network without the depth to compute $z$ cannot be
exact for $p$, but it can be exact for another $q$. Daras et
al.~\cite{daras2023consistent} show that a network is exact for the distribution it
generates when its score is the gradient of a log-density and it is \emph{consistent}
(each estimate is the mean of what its own stochastic sampler generates from that
iterate). We also call a sampler \emph{exact} when its iterate at level $s$ has the
distribution of $x(s)$ with $Y \sim q$. The flow of the exact velocity is an exact
sampler \cite{lipman2023flow,liu2023flow}, and so is any stochastic sampler with the
same marginals.

\begin{proposition}[The first evaluation fixes the mean]
\label{prop:exact}
Let $q$ have mean $m$. Run an exact sampler, and let $\hat y(s)$ be the exact estimate at
its iterate at level $s$, so that $\hat y_t = \hat y(s_t)$.
\begin{enumerate}[label=(\roman*),nosep,leftmargin=*]
  \item The first-step estimate is the mean, $\hat y(1) = m$.
  \item Every later estimate has this mean, $\mathbb{E}[\hat y(s)] = m$, and as
    $s \to 0$ the estimate tends in distribution to a draw from $q$.
  \item For every continuous convex function $\ell$ on $[0, 1]^N$, the value
    $\mathbb{E}\, \ell(\hat y(s))$ rises as $s$ falls, from $\ell(m)$ to
    $\mathbb{E}_q\, \ell(Y)$.
\end{enumerate}
\end{proposition}

\begin{proof}
At $s = 1$ the input is $\varepsilon$, which is independent of $Y$, and this gives
(i). Since the sampler is exact, $\hat y(s)$ has the distribution of
$\mathbb{E}_q[Y \mid x(s)]$, and the tower property gives (ii). Part (iii) compares the
distributions at two levels, so we may place them on any common space, which need not be the
sampler's trajectory. Let $\xi(s) = x(s) / (1 - s) = Y + \frac{s}{1 - s} \varepsilon$, the
process plus noise in its own units. For $s' < s$, adding independent Gaussian noise to
$\xi(s')$ gives a variable with the distribution of $\xi(s)$ jointly with $Y$. Extra noise can
only hide information about $Y$, so $\mathbb{E}[Y \mid \xi(s)]$ is an average of
$\mathbb{E}[Y \mid \xi(s')]$, and Jensen's inequality gives the rise. The last end
value holds because $\mathbb{E}\, \| \hat y(s) - Y \|_2^2 \leq
\mathbb{E}\, \| \xi(s) - Y \|_2^2 \to 0$.
\end{proof}

\paragraph{Intuition.}
{\itshape In our tasks, the input fixes the answer. A Game of Life board has a single
future, and each puzzle has a single solution. If the network's distribution $q$ gives a
cell more than one value, this is uncertainty of the network. When one pass cannot
compute a cell, the first estimate is a blur between its possible values. The later
steps turn the blur into a clean value in each run, but this value is a draw from the
same uncertainty, so the cell is right no more often than the blur allows. An AR sampler
conditions each frame on the finished frames before it and only has to apply the rule
once, so its first estimate can already be sharp.\par}

By part (ii), the drift is zero. This is the annealing described in the introduction.
With $\ell(y) = \| y - v \|_2^2$ for a fixed sequence $v$, part (iii) shows that the
squared error to $v$ rises by $\operatorname{tr} \operatorname{Cov}_q(Y)$. A decoded cell or a solved puzzle is not linear in the coordinates,
so its accuracy can still change.

The deterministic sampler we use is exact only with small steps. With large steps, even
the exact velocity can move the mean, since the later steps round the first estimate. Chen et
al.~\cite{chen2023sampling} show that a stochastic sampler with small steps, stopped at
a small noise level, samples close to $q$ when the network has a small weighted score
error on the marginals of $q$. If the first-step estimate is also close to $m$, the mean
of the output stays close to the first-step estimate.

\subsection{Scope}

\paragraph{Choice of states.}
The depth of a transition depends on which states the video shows. If the first frame
of a maze video already draws the route, $F_1$ is as deep as the solution and AR has no
advantage. In our puzzle videos, a transition is one deduction, which depends only on
the current board.

\paragraph{Blocks.}
With blocks of $b$ frames, as in \cref{sec:formulation}, a sampler has $H/b$ first
evaluations, each made with the earlier blocks finished. \Cref{prop:exact} applies to
each block given the blocks before it. Joint generation is the case $b = H$ and AR the
case $b = 1$. With larger blocks, a block needs more depth and the sampler has fewer
first evaluations.

\paragraph{Readouts, direct prediction and latents.}
\Cref{prop:exact,prop:separation} also apply to a model that generates only the answer
frame, so they do not compare joint generation with direct prediction. We measure this
comparison in \cref{sec:results_gol} and the sections after it. A latent video is also a process, so
\cref{prop:targets,prop:exact} hold in latent space. A decoded cell is a nonlinear
function of the latents. For decoded cells, \cref{prop:separation} holds with the
decoder counted in the depth, and the drift of an exact flow does not need to be zero.
A distribution can also hold an answer in a correlation between coordinates, as in the
states $(U, U \oplus z(c))$ with a fair bit $U$, so \cref{prop:exact} only fixes the
means of the coordinates and of linear functions of them.

\paragraph{Trained networks.}
\Cref{prop:exact} assumes a network that is exact for some distribution. A trained
network may not be exact for any distribution, and the proposition then does not
apply. In our experiments, more denoising steps than the 40 we use do not raise
accuracy (\cref{sec:results_gol}).

\section{Network depth and one-pass prediction on Game of Life}
\label{sec:appendix_depth}

The video networks of Sec.~\ref{sec:results} have a fixed depth, so the depth
$D$ of Proposition~\ref{prop:separation} cannot be varied in them. This appendix
varies it in small transformers trained from scratch on Game of Life. One forward pass
of a network with $L$ layers predicts the next $K$ generations together, and chaining passes gives the block factorization of Sec.~\ref{sec:formulation} with
$b$ frames per block and one evaluation per block.

\paragraph{Setup.}
Boards are $12 \times 12$ tori, grown from a random soup in which each cell
is alive with probability 1/2. Test boards start exactly four generations
after the soup. Training draws fresh boards at every update and starts them
between 4 and 15 generations after the soup. The network is a transformer of
width 256 with 8 heads and full attention over the 144 cells of the starting
board and the $144K$ cells of the output frames, which enter as mask tokens.
Every output frame is supervised, with a binary cross-entropy per cell. We
train one network for each depth $L \in \{1, 2, 3, 4, 6, 8, 12\}$, each
$K \in \{1, \dots, 6, 8, 10, 12\}$ and three seeds, for 60,000 AdamW updates
at batch size 64 with a peak learning rate of $3 \times 10^{-4}$ and cosine decay, 189 networks in all. The test set holds 2,000 boards, and a board counts as solved when all 144 cells of the scored frame are correct. We write $K^\star$ for the largest $K$ whose network
solves at least 90\% of the test boards at frame $K$. Chained passes apply the
network trained with $K = b$ to the last frame of the previous pass, $12/b$
times, and are scored at frame 12.

\begin{figure}[t]
  \centering
  \includegraphics[width=\columnwidth]{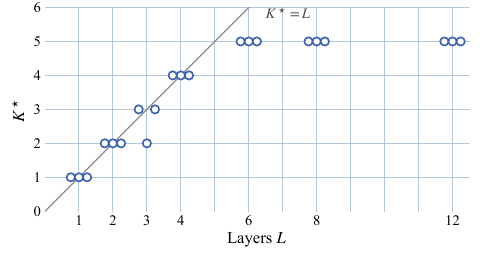}
  \caption{\textbf{One-pass prediction against depth.} Largest number of
    Game of Life generations that one forward pass predicts on at least 90\%
    of test boards, for each seed. The grey line marks one generation per
    layer.}
  \label{fig:gol_depth_reach}
\end{figure}

\begin{table*}[t]
  \centering
  \small
  \input{tables/gol_depth/gol_depth.tex}
  \caption{\textbf{Depth sweep on Game of Life.} Solve rate (\%) of
    transformers with $L$ layers on 2,000 test boards. (a) One pass predicting
    $K$ generations, scored at generation $K$. (b) $n$ chained passes of $b$
    generations each, written $n \times b$, scored at generation 12. One pass
    over all twelve generations is column $K = 12$ of (a). Each cell gives the median of
    three seeds. Values below 10\% are grey.}
  \label{tab:gol_depth}
\end{table*}

\paragraph{Results.}
Up to four layers, one pass predicts one generation per layer: $K^\star = L$
for every seed at $L = 1, 2$ and 4, and for two of three seeds at $L = 3$
(\cref{fig:gol_depth_reach}). From $L = 6$ to $L = 12$, $K^\star$ stays at 5.
For $K \le K^\star$, the median solve rate is above 95\%, and for larger $K$
it is at most 2.2\% (\cref{tab:gol_depth}a).
One pass over all twelve generations, the joint case $b = H$, has a median
solve rate of at most 2.2\% at every depth (\cref{tab:gol_depth}a, $K = 12$). Chained passes reach generation 12 whenever
each pass stays within $K^\star$. With $b \le K^\star$, the median solve rate
at generation 12 is at least 98.9\%, and with $b > K^\star$ it is at most
2.3\% (\cref{tab:gol_depth}b). Generation 12 is out of reach for one pass
at every depth tested and within reach of chained passes at every depth.
Of the 189 networks, three failed to train, two of them by diverging.

These values of $K^\star$ are for 60,000 updates. At $L = 8$, one
seed's network for $K = 6$ reached 76.8\% and was still improving when
training stopped, while the other two seeds stayed near 2\%, so more training
may raise $K^\star$ at depths 6 to 12. The sweep therefore reports what training reaches at this budget, whereas Proposition~\ref{prop:separation} concerns the limit at a fixed depth.

\section{Denoising steps and frame edits in joint generation}
\label{sec:appendix_joint}

This appendix gives the protocol of \cref{sec:results_joint} and the solve rate of the LingBot joint models against the number and placement of denoising steps.

\paragraph{Setup.}
All runs sample from the trained joint models without further training. These are the joint models of
\cref{tab:gol} at $H = 5$, 7 and 10, each on the 1,000 test puzzles of its
horizon. Within a
model, every setting draws the same noise for each puzzle. The sampler runs
40 steps by default, at noise levels $s = \sigma t / (1 + (\sigma - 1) t)$ for
$t = 1, \frac{39}{40}, \dots, \frac{1}{40}$, where the shift $\sigma$ sets how many
of them lie at high noise. Shifts of 1, 3, 6 and 24 place 4, 9, 14 and 28 of the 40 steps, respectively, above noise level $s = 0.92$, where $s = 1$ is pure noise as in Proposition~\ref{prop:targets}. Shift 3 is the default.

\begin{table}[t]
  \centering
  \small
  \input{tables/gol_denoising_steps/gol_denoising_steps.tex}

  \vspace{0.5em}
  \input{tables/gol_h10_generations/gol_h10_generations.tex}
  \caption{\textbf{Joint generation against denoising steps.} Top,
    final-state solve rate (\%). Bottom, puzzles (\%) on which each generation
    of the $H = 10$ model at 40 steps is correct, and on which it is the rule
    successor of the model's own previous frame.}
  \label{tab:joint_steps}
\end{table}

\paragraph{Denoising steps.}
One step solves 89.2\% of the $H = 5$ puzzles but only 19.6\% of the
$H = 7$ puzzles, and five steps solve 98.8\% and 95.5\%
(\cref{tab:joint_steps}). Further steps add at most 2.1 points. At $H = 10$
the solve rate stays between 2.0\% and 2.8\% from 1 to 100 steps. Spending
more of the 40 steps at high noise does not help either. From shift 1 to
shift 24, the $H = 7$ solve rate rises by 0.3 points [$-0.2$, 0.8], and
$H = 10$ stays at 2.5--2.6\%.

\paragraph{Clean estimates.}
At each step, the sampler's estimate of the clean video is
$x_s - s\, f_\theta(x_s, s, c)$ for the velocity network $f_\theta$
(\cref{prop:targets}). We decode it at every step of the
$H = 7$ model and record, for each solved puzzle, the first evaluation from
which the estimate of generation 7 equals the final output. Under every shift, generation 7 of the median puzzle is fixed at noise level $s \approx 0.95$, which the sampler reaches after 3 to 22 of the 40 evaluations depending on the shift. When the sampler runs 3 to 20 steps in total, it is fixed within the first four evaluations.

\paragraph{Frame edits.}
To test whether generation 7 is computed from generation 6, we pin
generation 6 of the $H = 7$ model during sampling, and generation 4 of the
$H = 5$ model in a second run. At every step, the pinned frame's latent
is replaced by the encoded edited board, noised to the step's level with the
run's own noise, and after the last step by the clean edit, while the other frames are sampled as usual. The edit is the true board or the true board with 8 or 32 cells flipped at random, and every pinned frame decodes as its edit. On the
cells where the rule successor of the edited board differs from the true
generation 7, we count how often generation 7 shows the successor of the
edit, and likewise generation 5 at $H = 5$. A model that derives each frame
from the previous one by the rule would follow the edit on all of these
cells.

Pinning the true board raises the
$H = 7$ solve rate by 0.8 points [0.3, 1.4] and leaves the outcome of every
$H = 5$ puzzle unchanged (\cref{tab:joint_edits}). With 8 flipped cells, the whole frame after the pinned one
is the rule successor of the edited board on only one puzzle per $H$, and
with 32 cells on none.

\paragraph{True boards at $H = 10$.}
For \cref{tab:h10_pins}, true boards are pinned in the same way at several
generations of the $H = 10$ model, and we read from a non-pinned generation $r$. When pinned generations follow $r$, generation $r$ is left out of the
video encoded for the pins, so no pinned latent carries its board.

\section{Solution-video dataset}
\label{sec:appendix_dataset}

\begin{figure*}[t]
  \centering
  \includegraphics[width=\textwidth]{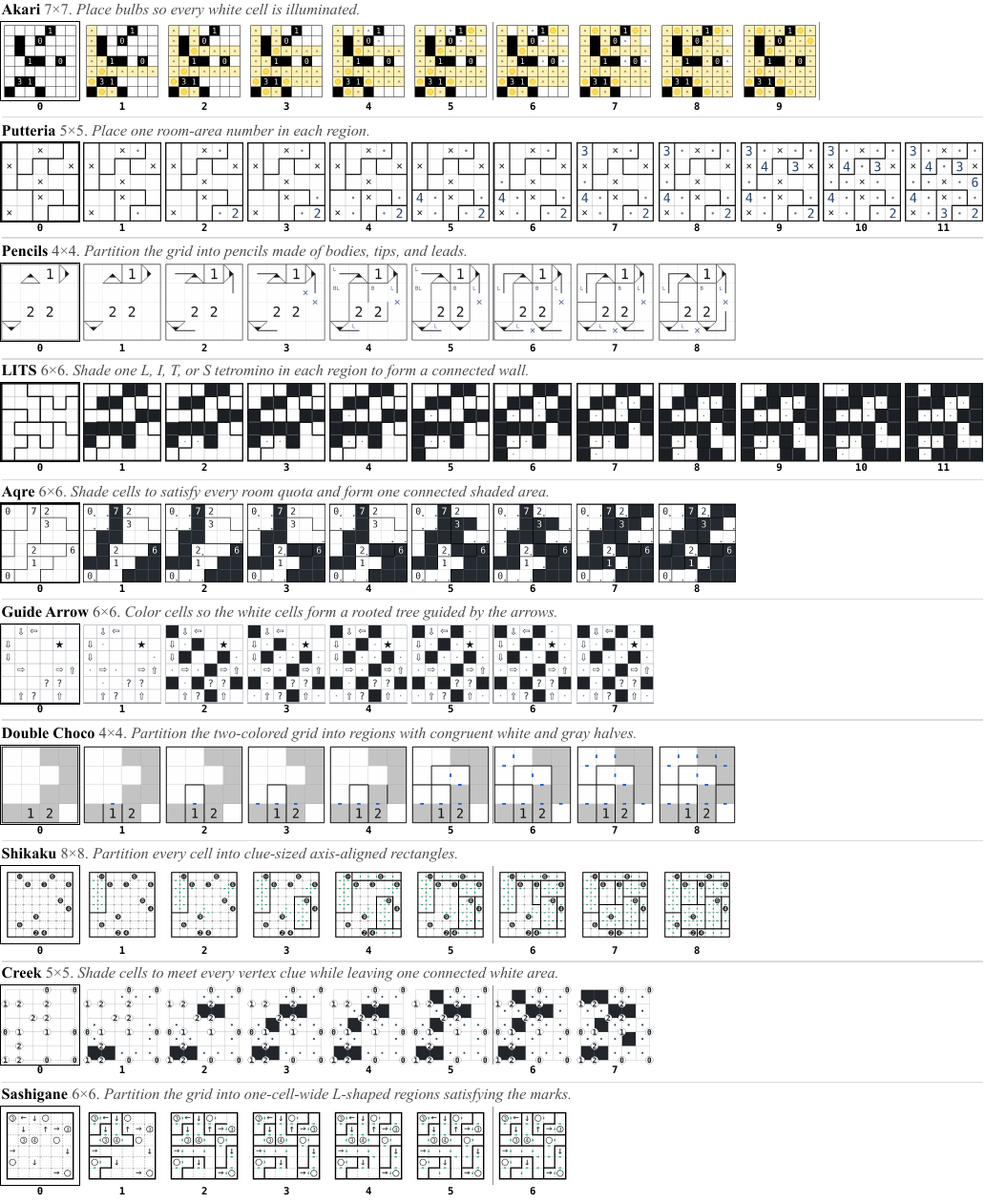}
  \caption{\textbf{Solution videos of the puzzle games.} Every frame of one
    solver trajectory per game, from the puzzle (frame~0) to the solution,
    with the board size and the game's objective.}
  \label{fig:games_gallery}
\end{figure*}

\begin{table}[!tb]
  \centering
  \small
  \setlength{\tabcolsep}{4pt}
  \input{tables/dataset/dataset.tex}
  \caption{\textbf{The compared games and their pools.} Each pool holds
    10,000 puzzles on the board size of our experiments, and 5,000 for
    Aqre.}
  \label{tab:games}
\end{table}

\renewcommand{\dblfloatpagefraction}{0.8}
\makeatletter
\setlength{\@fptop}{0pt}\setlength{\@dblfptop}{0pt}
\setlength{\@fpsep}{\textfloatsep}\setlength{\@dblfpsep}{\dbltextfloatsep}
\makeatother
\begin{figure*}[p]
  \centering
  \includegraphics[width=\textwidth]{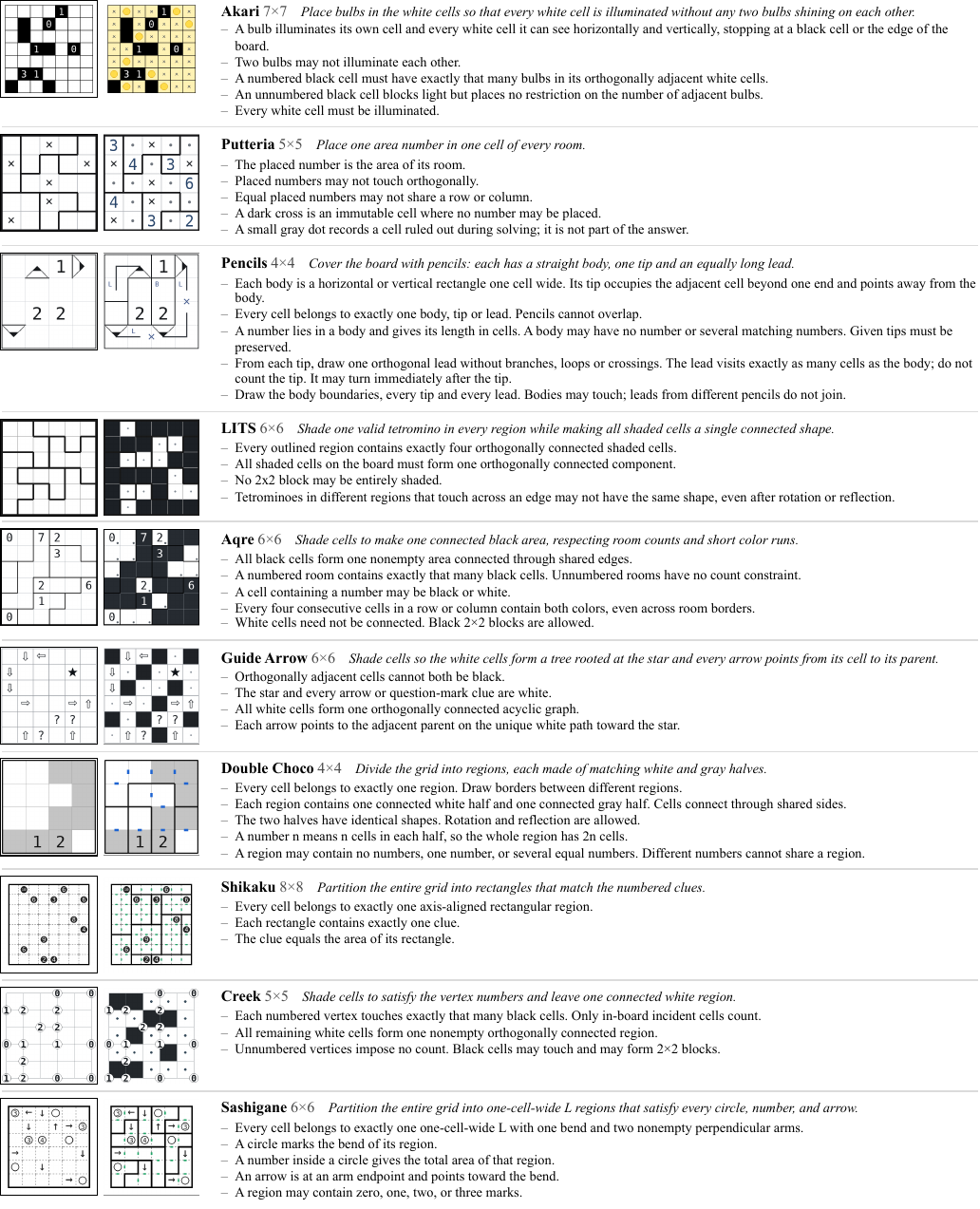}
  \caption{\textbf{Rules of the compared games.} The objective and rules of
    each game, beside the puzzle and solution of one trajectory.}
  \label{fig:game_rules}
\end{figure*}

\begin{figure*}[p]
  \centering
  \includegraphics[width=\textwidth]{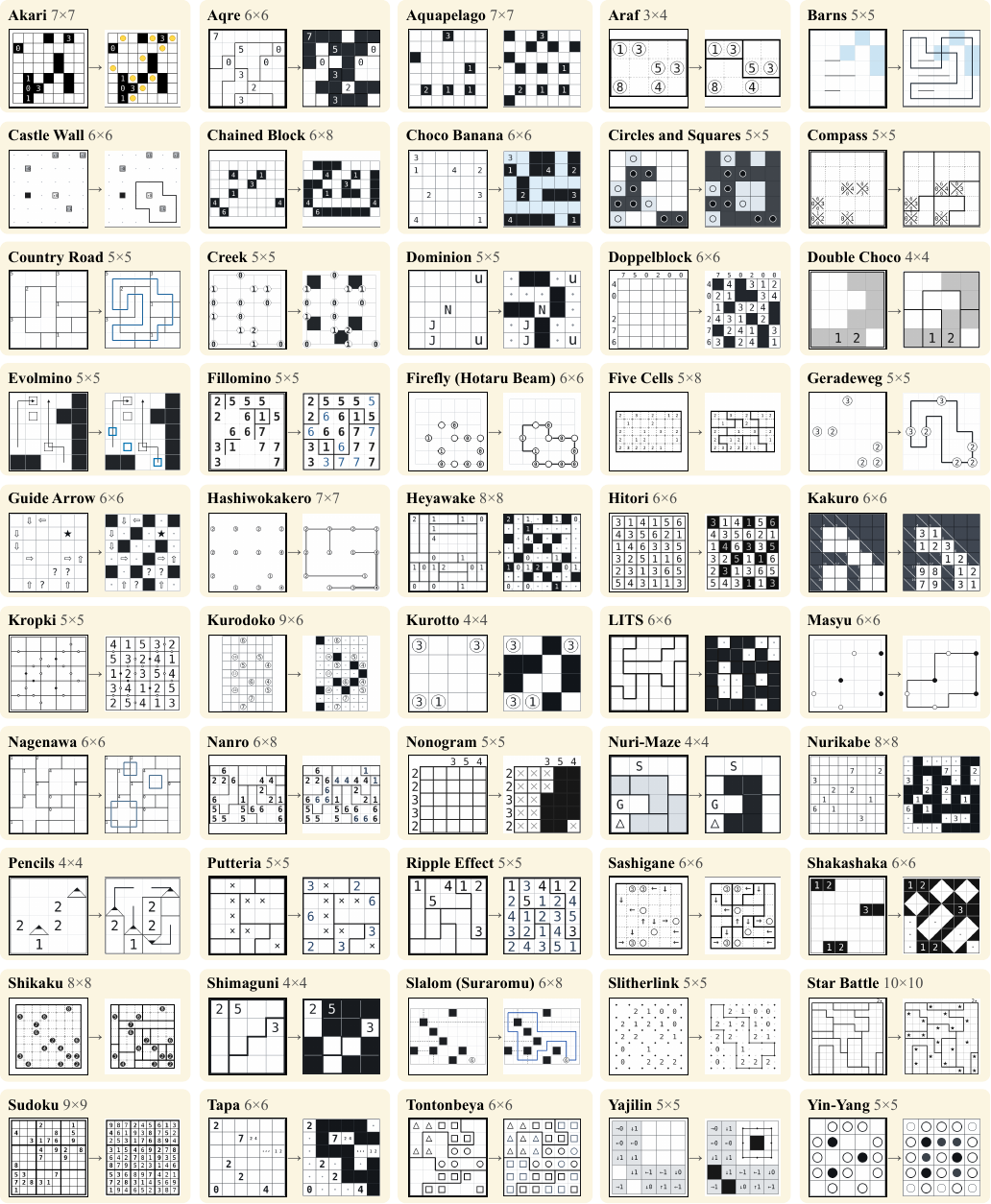}
  \caption{\textbf{The puzzle games of the dataset.} The puzzle and its
    solution for one puzzle of each of the 50 games.}
  \label{fig:games_all}
\end{figure*}

All puzzle games are produced by the pipeline of \cref{fig:overview}. A
generator samples a puzzle with a unique solution, and a solver derives the
solution by documented solving techniques, without guessing. Each frame
shows the board after one round of deductions by a single technique, so the
video runs from the puzzle to its solution (\cref{fig:games_gallery}), and
\cref{fig:game_rules} states the rules of the ten games we compare. When
a technique utilizes intermediate states that the answer doesn't need, the frame also draws
them as cues (e.g. a cross on an Akari cell, indicating that the cell cannot hold a bulb, or a dot on a
Putteria cell, indicating that the cell cannot hold its room's number).

The dataset has two parts, with 3,324,006 puzzles in all. The first covers
50 puzzle games, Sudoku among them, with 1,460,006 puzzles
(\cref{fig:games_all}). The second is Sudoku with extra rules, 1,864,000
puzzles in 328 families, one with the standard rules, 29 with a single extra
rule and 298 with a pair of them (Appendix~\ref{sec:appendix_sudoku}). For
the experiments, the same pipeline also renders and decodes Game of Life,
with 10,000 boards for each horizon of 2, 5, 7 and 10 generations.

\begin{figure*}[t]
  \centering
  \includegraphics[width=\textwidth]{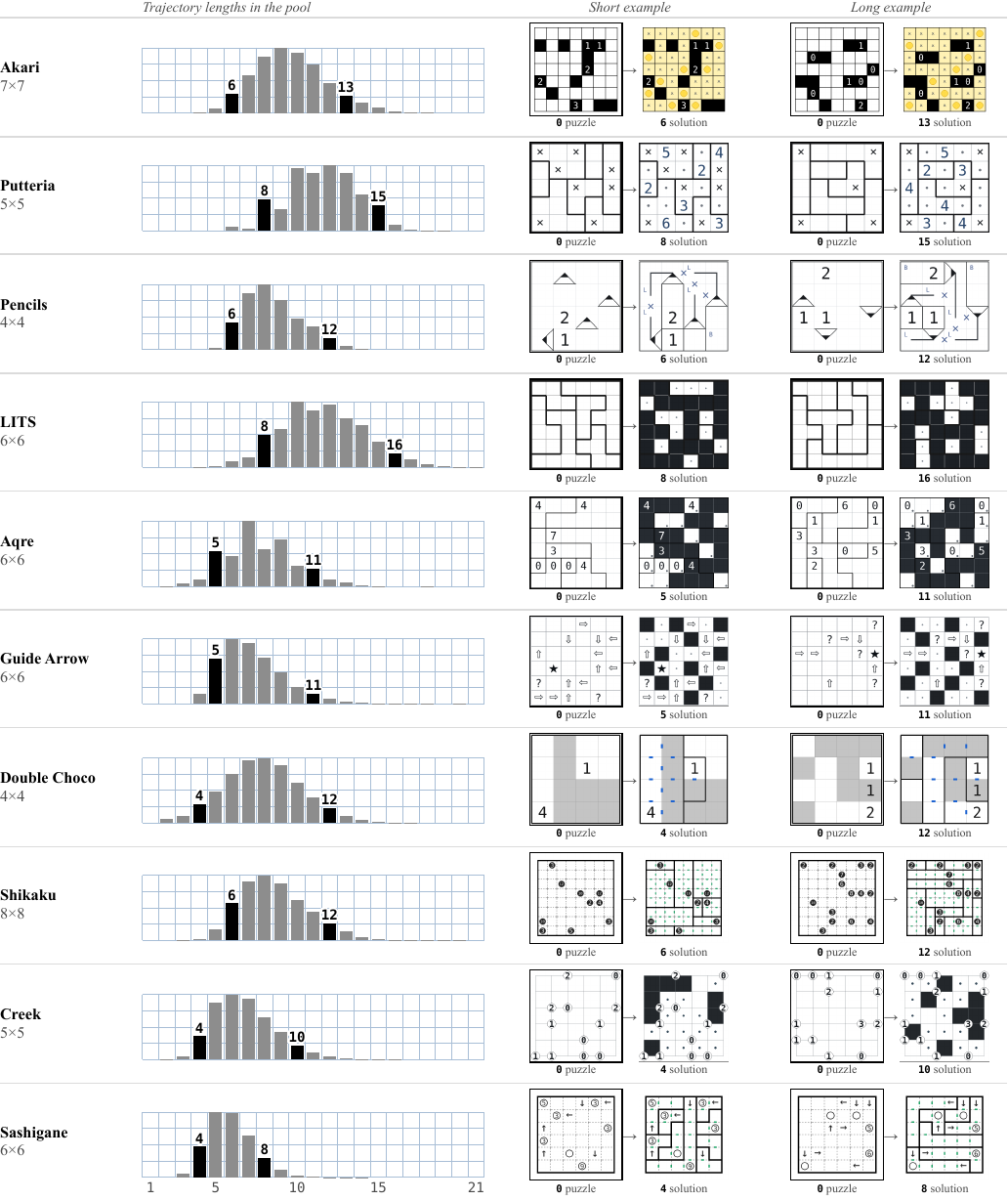}
  \caption{\textbf{Trajectory lengths of the puzzle games.} Lengths over each
    game's pool, with the puzzle and solution of a short and a long
    trajectory from it, the first puzzles of the pool at the 5th and 95th
    percentiles of length.}
  \label{fig:games_lengths}
\end{figure*}

We compare ten of the 50 games, each on one board size (\cref{tab:games}).
Within a game's pool of puzzles, trajectory lengths vary
widely (\cref{fig:games_lengths}). In every game, the 95th percentile of
length is at least 1.8 times the 5th.

Every state is drawn at $384\times384$ pixels with fixed geometry, so that a decoder can read the discrete state back from each frame, and generated videos are scored on the decoded states. Each game in our experiments uses one set of puzzles on one board size. On these sets, no two consecutive frames of a trajectory are identical. Every rendered state also decodes exactly after an encode--decode round trip through the video VAE. The same pipeline produces Sudoku with extra rules (\cref{fig:sudoku_variants},
Appendix~\ref{sec:appendix_sudoku}).

\section{Sudoku with extra rules}
\label{sec:appendix_sudoku}

\begin{figure*}[t]
  \centering
  \includegraphics[width=\textwidth]{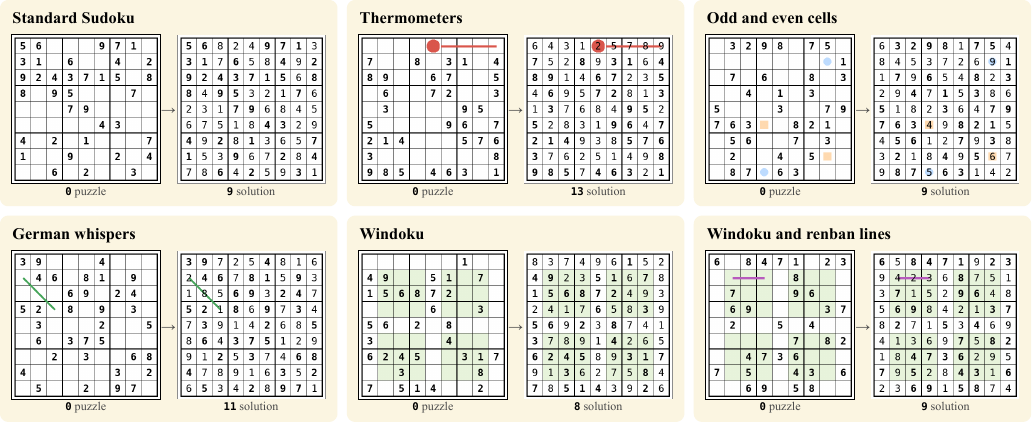}
  \caption{\textbf{Sudoku with extra rules.} Puzzle and solution for the
    standard rules, four single extra rules and one pair of extra rules.}
  \label{fig:sudoku_variants}
\end{figure*}

\begin{figure*}[t]
  \centering
  \begin{minipage}[c]{\columnwidth}
    \centering
    \includegraphics[width=\linewidth]{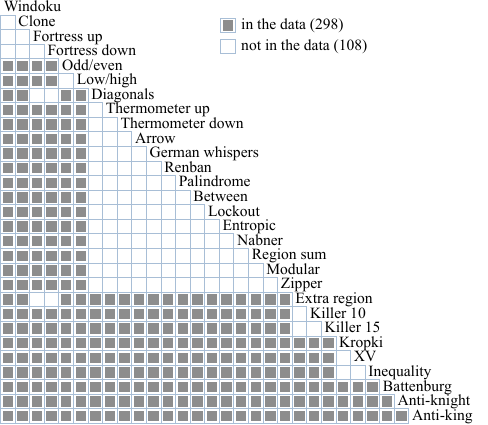}
  \end{minipage}\hfill
  \begin{minipage}[c]{\columnwidth}
    \caption{\textbf{Two-rule Sudoku families.} Each cell pairs the rule ending
      its row with the rule heading its column. Pairs whose marks could overlap
      on the board, such as two line rules, are not in the data. We also exclude pairs with incompatible rules.}
    \label{fig:sudoku_pairs}
  \end{minipage}
\end{figure*}

The trajectory generator behind the puzzle games of Sec.~\ref{sec:setup} also
produces trajectories for Sudoku with extra rules. Every puzzle is a
$9\times9$ Sudoku with the standard rules, which might also include one or two of 29 extra
rules, such as killer cages, arrows, thermometers, Kropki dots and the
anti-knight rule. The extra rules are drawn on the board
(\cref{fig:sudoku_variants}), and have a corresponding text prompt stating them. The data
contain the base Sudoku, 29 one-rule families and 298 two-rule families
(\cref{fig:sudoku_pairs}). Each frame of a trajectory applies one round of a
single solving technique. 

\section{Puzzle games in full}
\label{sec:appendix_puzzles}

\begin{table*}[t]
  \centering
  \small
  \setlength{\tabcolsep}{4.5pt}
  \input{tables/puzzle_games_full/training.tex}
  \caption{\textbf{Training and rollouts on the puzzle games.} Updates
    trained and at the selected checkpoint, and the mean frames and network
    evaluations (NFE) of an AR rollout per test puzzle.}
  \label{tab:puzzles_training}
\end{table*}

\begin{table*}[t]
  \centering
  \small
  \setlength{\tabcolsep}{5pt}
  \input{tables/puzzle_games_full/paired.tex}
  \caption{\textbf{Paired differences on the puzzle games.} Difference in
    final-state solve rate (points) with its uncorrected 95\% interval, and the exact
    McNemar $p$ after Holm's correction over the 30 tests of the table.}
  \label{tab:puzzles_paired}
\end{table*}

\paragraph{Training.}
Each model first trains for 20k updates, and we then measure its solve rate on
100 fixed training puzzles. If the rate is below 90\%, the model keeps training
and is measured again (20k more updates if the rate is below 85\%, and
10k more otherwise). If the rate is between 90\% and 94\%, the model trains
for 10k more updates and stops, and at 95\% or more it stops. We allocate a maximum
training budget of 100k updates; if this is reached, we stop.
Afterwards, checkpoints are selected on 128
validation puzzles over the whole run.

Under this rule, the joint and AR models of a game can train for different
numbers of updates. We find that neither scheme consistently trains longer
(\cref{tab:puzzles_training}). We also compare the two with training
capped at 40k updates, selecting each run's checkpoint on validation within its
first 40k updates (\cref{tab:puzzles_40k}). AR leads by 2.9 to 28.9 points on eight of the ten games,
and has similar results on Sashigane (0.6 points [$-2.6$, 3.9]) and Shikaku
($-2.5$ points [$-6.4$, 1.5]).

\begin{table}[t]
  \centering
  \small
  \setlength{\tabcolsep}{3.5pt}
  \input{tables/puzzle_games_full/equal40k.tex}
  \caption{\textbf{Puzzle games within 40k updates.} Checkpoints selected
    within the first 40k updates of the runs of
    \cref{tab:puzzles_training}, their final-state solve rate (\%), and AR minus
    joint in points with its 95\% interval.}
  \label{tab:puzzles_40k}
\end{table}

\paragraph{Test puzzles and statistics.}
Each game's test puzzles are held out from training and validation. For \cref{tab:puzzles} we use the first 1,000 of each game. We test every pairwise
difference with an exact McNemar test on the puzzles that only one of the two
schemes solves, with Holm's correction over the 30 tests
(\cref{tab:puzzles_paired}). 

\begin{table*}[t]
  \centering
  \small
  \setlength{\tabcolsep}{4.5pt}
  \input{tables/puzzle_games_full/thirds.tex}
  \caption{\textbf{Puzzle games by length thirds.} Future states in each
    third of the test puzzles, the difference in solve rate (points) on the
    short and the long third, and its change from the short to the long
    third with a 95\% interval. The mean change
    weights the games equally.}
  \label{tab:puzzles_thirds}
\end{table*}

To create the Short and Long columns of \cref{tab:puzzles}, we cut each game's test puzzles at the two trajectory lengths whose cumulative counts come closest to one third and two thirds of the puzzles, so that puzzles of equal length fall in the same third (\cref{tab:puzzles_thirds}).

\section{Training settings, exposure and inference cost}
\label{sec:appendix_cost}

All models train with a timestep shift of 5. Checkpoints are selected on 128
validation puzzles. On GoL, models train for 20k updates\footnote{Joint models see more
target tokens per update than AR models (\cref{tab:exposure_cost}). So this only compares training steps, not actually tokens seen during training.}. The Wan joint model at
$H = 7$ was still improving on validation at 20k updates, so it trains for
40k. The Wan models also stop at a 99\% validation
solve rate. On the puzzle games, an AR rollout stops at the first
frame that leaves the decoded state unchanged or after 48 frames, whichever
comes first.

\begin{table*}[t]
  \centering
  \small
  \setlength{\tabcolsep}{5pt}
  \input{tables/exposure_cost/exposure_cost.tex}
  \caption{\textbf{Training exposure and inference cost.} Training up to the
    selected checkpoint, in optimizer updates and target latent tokens,
    and the mean cost per test puzzle over all test puzzles (4,000 for Akari),
    in generated frames and network evaluations (NFE).}
  \label{tab:exposure_cost}
\end{table*}

Training and evaluating all models took about 8,100 RTX 4090-equivalent
GPU-hours (\cref{tab:compute}).

\begin{table}[t]
  \centering
  \small
  \input{tables/compute/compute.tex}
  \caption{\textbf{Compute.} Approximate RTX 4090-equivalent GPU-hours to
    train and evaluate the models of each part of \cref{sec:results}.}
  \label{tab:compute}
\end{table}

\section{Akari trajectory controls in full}
\label{sec:appendix_controls}

\begin{table*}[t]
  \centering
  \small
  \setlength{\tabcolsep}{5pt}
  \input{tables/akari_controls_full/akari_controls_full.tex}
  \caption{\textbf{Akari trajectory controls in full.} Rate (\%) at which the
    last frame (Final) or any generated frame (Any frame) decodes to the
    solution. Steps are per frame for AR and in total otherwise. At cap
    counts AR rollouts that reach 48 frames. Best in bold.}
  \label{tab:controls_full}
\end{table*}

The shuffled AR model often reaches the solution and generates past it
(\cref{tab:controls_full}). Some
frame of its rollout decodes to the solution on 34.0\% of puzzles, but the last frame only on 10.7\%, and 47 rollouts run to the cap. 

With 10 denoising steps
per frame, the shuffled AR model ends on the solution 6.2 points more often
[4.2, 8.2], which still leaves it at 16.9\%. The other AR models gain
0.4 points [$-0.7$, 1.5] with solver-ordered bulbs and 0.1 points [$-1.5$, 1.7]
with randomly ordered bulbs, so 5 steps per frame do not limit them.

\begin{table*}[t]
  \centering
  \small
  \setlength{\tabcolsep}{6pt}
  \input{tables/akari_removed_frames/akari_removed_frames.tex}
  \caption{\textbf{Bulb trajectories against the original, by removed
    frames.} Paired change in final-state solve rate (points, bulb minus
    original) on all 4,000 Akari test puzzles, grouped by the number of frames
    the bulb trajectory removes, with 95\% intervals.}
  \label{tab:removed_frames}
\end{table*}

AR loses more with the bulb trajectories as they remove more frames, from
1.5 points [$-0.3$, 3.7] when no frame is removed to 23.6 points [18.7, 28.8] when
five or more are (\cref{tab:removed_frames}). Joint generation
gains 8.4 to 10.6 points when one to four frames are removed and 1.8 points
[$-3.6$, 7.3] when five or more are. Puzzles that lose more frames also have
longer original trajectories, so these trends mix the two properties.

\section{Future work}
\label{sec:appendix_future}

Our results leave three directions open, which explore how the frames are
sampled, whether a model can undo a frame, and how a model can learn from the
frames it samples.

\paragraph{Sampling.}
We compare the two extremes, joint denoising of the whole video and AR
generation of one frame at a time, conditioned on finished frames.
Intermediate block sizes, with several frames denoised jointly in each block,
remain to be explored. AR samplers can also condition on frames that are not
yet clean, as diffusion forcing does by giving each frame its own noise level
\cite{chen2024diffusion} and pipelined generation does by starting each chunk
once the one before it is partly denoised \cite{sandai2025magi}. Our analysis
assumes clean context, so the serial depth of these samplers is
open.

\paragraph{Backtracking.}
Our training trajectories never undo a frame. An AR model sees each frame it
has generated before it produces the next, so it could in principle notice a
wrong deduction and undo it in a later frame, whereas a joint model settles
all frames together. Training on trajectories that record search, with wrong
branches and their retraction, may teach video models to correct their
mistakes in this way.

\paragraph{Reinforcement learning.}
Language models are trained with reinforcement learning on chains of thought
that they sample, with a reward when the chain reaches a correct answer. An AR
video model samples its frames one after another in the same way. Every puzzle
in the pipeline comes with a checker that decodes a frame and tests it against
the rules, so each game can be an environment for reinforcement learning
on a model's chains of frames, rewarding a solved final state or each frame
that follows the rules.

\makeatletter
\twocolumn[{\section{Joint generation at a fixed length}
  \label{sec:appendix_fixed_length}
  \vspace{2pt}
  \centering
  \small
  \def\@captype{table}\setlength{\tabcolsep}{5pt}
  \input{tables/joint_fixed_length/lengths.tex}
  \caption{\textbf{Joint generation at three fixed lengths.} Final-state solve
    rate (\%) with 95\% intervals, at the shortest, rounded mean and longest
    length of each game's training trajectories.}
  \label{tab:fixed_length_lengths}
  \vspace{1.5em}
  \setlength{\tabcolsep}{4pt}
  \input{tables/joint_fixed_length/mismatch.tex}
  \caption{\textbf{Solve rate by frames generated minus reference length.}
    Final-state solve rate (\%) with 95\% intervals. Joint generation at the
    reference length and AR are shown for the same puzzles.}
  \label{tab:fixed_length_rates}
  \vspace{\dbltextfloatsep}
}]
\makeatother

\begin{table*}[t]
  \centering
  \small
  \setlength{\tabcolsep}{5pt}
  \input{tables/joint_fixed_length/ratio.tex}
  \caption{\textbf{Solved puzzles relative to the reference length.} Puzzles
    solved at the fixed length, as a percentage of those solved at the
    reference length, with 95\% intervals.}
  \label{tab:fixed_length_ratio}
\end{table*}

\begin{figure*}[t]
  \centering
  \includegraphics[width=\textwidth]{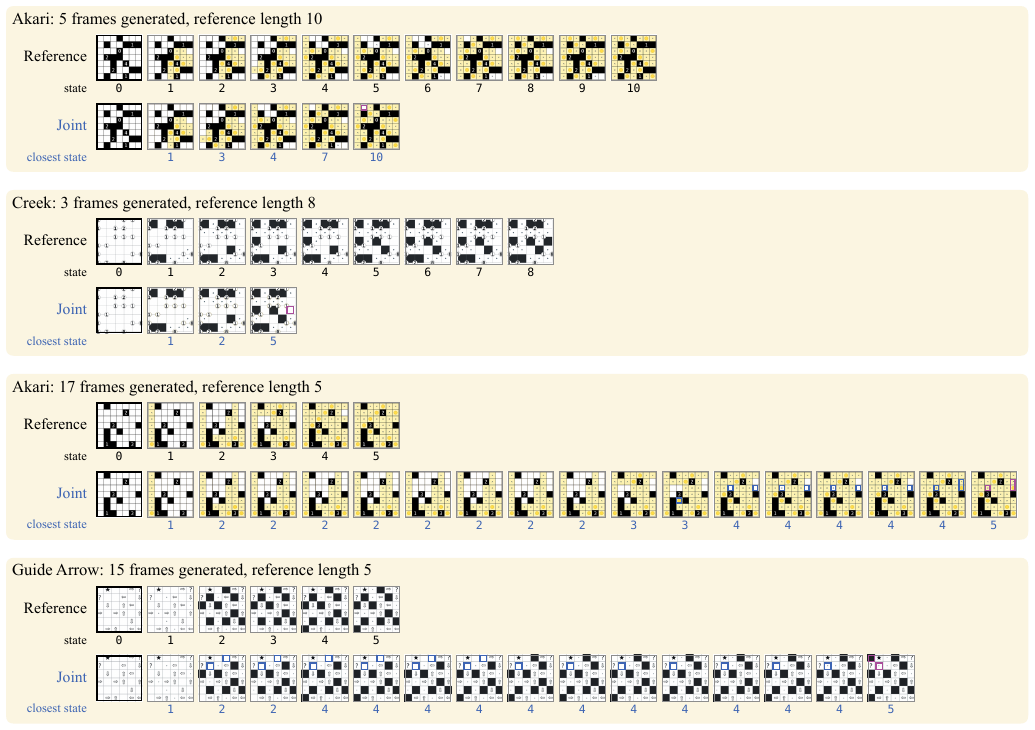}
  \caption{\textbf{Failed videos with too few and too many frames.} Four
    puzzles that joint generation solves at the reference length, with their
    reference trajectory. The number under each joint frame is the closest
    reference state. Blue outlines mark cells that differ from that state, and
    purple outlines mark wrong cells in the last frame.}
  \label{fig:fixed_length_examples}
\end{figure*}

\begin{figure*}[t]
  \centering
  \includegraphics[width=\textwidth]{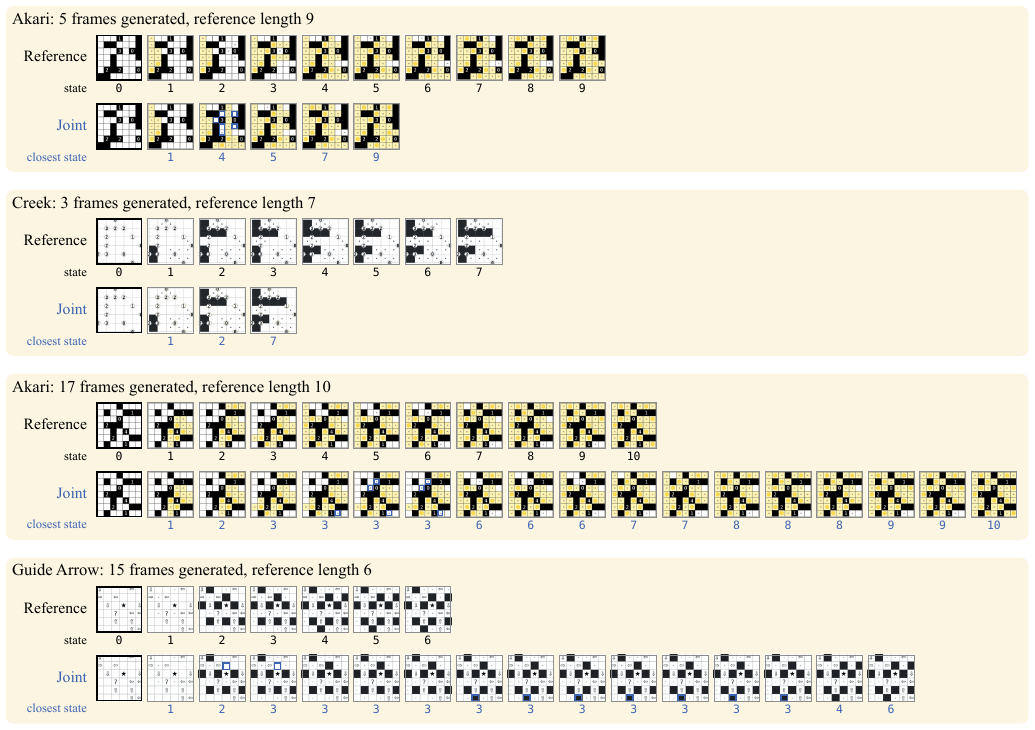}
  \caption{\textbf{Solved videos with too few and too many frames.} As in
    \cref{fig:fixed_length_examples}, for four videos that solve the puzzle.}
  \label{fig:fixed_length_solved}
\end{figure*}

\noindent In the main comparison, joint generation is given the length of the
reference trajectory, which on the puzzle games it would otherwise have to
predict (\cref{sec:setup}). In this appendix, we explore what would happen if
it generated a fixed number of frames instead. We use the six games on which
joint generation solves the most puzzles (Akari, Aqre, Creek, Guide Arrow,
Pencils and Putteria). The
models, denoising steps and test puzzles are those of the main comparison. Each
test puzzle is generated at the shortest, the rounded mean and the longest
length of the game's 1,000 training trajectories.

At the rounded mean length, joint generation solves almost as many puzzles as
at the reference length (\cref{tab:fixed_length_lengths}). Within some games the reference lengths don't vary much, and about
half the test puzzles are within one frame of the rounded mean length, so games
with more varied lengths would likely lose more at a single fixed length. Joint
generation solves far fewer puzzles at the shortest length than at the longest.
Since one fixed length is too short for some puzzles and too long for
others, \cref{tab:fixed_length_rates,tab:fixed_length_ratio} group the videos by
how many frames they have too few or too many. Lacking frames hurts performance
much more than having extra ones. One or two extra frames make no clear
difference, and four or more lose less than a tenth of the puzzles solved at
the reference length (about a quarter on Akari), whereas four or more missing
frames lose about half. This loss depends strongly on the game, from about three
quarters of the puzzles on Creek to under a tenth on Pencils.

We also measure how far into the solution each generated frame is, by matching
it to the closest state of the reference trajectory in pixels (the numbers under
the frames in \cref{fig:fixed_length_examples,fig:fixed_length_solved}). We do
this on the puzzles that joint generation solves at the reference length. With too many
frames, the joint model stretches the reference trajectory over the whole video
instead of finishing early and repeating the solution. The solution therefore
appears only near the end, in most videos in the last frame. When these
fail, the last frame is usually still closest to the solution.

\newpage
With too few frames, the video cannot show every reference state. In its first
half, the joint model advances only a little faster than the reference
trajectory, so the last frame is left to cover several states at once. On Akari
and Pencils, a failed video almost always ends closest to the solution, whereas
most failed Creek videos stop two or more states short of it.

%% file: tables/gol_depth/gol_depth.tex
\setlength{\tabcolsep}{0pt}
\begin{tabular}{@{}l!{\hspace{5pt}}w{c}{3.25em}w{c}{3.25em}w{c}{3.25em}w{c}{3.25em}w{c}{3.25em}w{c}{3.25em}w{c}{3.25em}w{c}{3.25em}w{c}{3.25em}!{\hspace{1.1em}}w{c}{3.7em}w{c}{3.7em}w{c}{3.7em}w{c}{3.7em}w{c}{3.7em}@{}}
\toprule
& \multicolumn{9}{l}{(a)~\markjoint\,One pass, scored at generation $K$} & \multicolumn{5}{l}{(b)~\markar\,Chained passes, \textbf{scored at generation 12}} \\
\cmidrule(r){2-10}\cmidrule(l){11-15}
$L$ & $K = 1$ & 2 & 3 & 4 & 5 & 6 & 8 & 10 & 12 & $12 \times 1$ & $6 \times 2$ & $4 \times 3$ & $3 \times 4$ & $2 \times 6$ \\
\midrule
1 & 100.0 & \textcolor{pencillight}{1.0} & \textcolor{pencillight}{0.1} & \textcolor{pencillight}{0.2} & \textcolor{pencillight}{0.2} & \textcolor{pencillight}{0.4} & \textcolor{pencillight}{0.6} & \textcolor{pencillight}{0.9} & \textcolor{pencillight}{1.6} & 100.0 & \textcolor{pencillight}{0.4} & \textcolor{pencillight}{1.4} & \textcolor{pencillight}{1.7} & \textcolor{pencillight}{1.8} \\
2 & 100.0 & 100.0 & \textcolor{pencillight}{0.8} & \textcolor{pencillight}{0.5} & \textcolor{pencillight}{0.5} & \textcolor{pencillight}{0.6} & \textcolor{pencillight}{0.9} & \textcolor{pencillight}{1.2} & \textcolor{pencillight}{2.0} & 100.0 & 100.0 & \textcolor{pencillight}{0.9} & \textcolor{pencillight}{1.4} & \textcolor{pencillight}{2.0} \\
3 & 100.0 & 100.0 & 100.0 & \textcolor{pencillight}{1.2} & \textcolor{pencillight}{0.8} & \textcolor{pencillight}{0.7} & \textcolor{pencillight}{1.1} & \textcolor{pencillight}{1.4} & \textcolor{pencillight}{2.1} & 100.0 & 100.0 & 99.9 & \textcolor{pencillight}{1.3} & \textcolor{pencillight}{2.2} \\
4 & 100.0 & 100.0 & 100.0 & 99.8 & \textcolor{pencillight}{1.6} & \textcolor{pencillight}{1.1} & \textcolor{pencillight}{1.1} & \textcolor{pencillight}{1.4} & \textcolor{pencillight}{2.2} & 100.0 & 100.0 & 99.9 & 99.7 & \textcolor{pencillight}{2.3} \\
6 & 100.0 & 100.0 & 100.0 & 99.9 & 95.7 & \textcolor{pencillight}{2.1} & \textcolor{pencillight}{1.3} & \textcolor{pencillight}{1.6} & \textcolor{pencillight}{2.2} & 100.0 & 100.0 & 100.0 & 99.7 & \textcolor{pencillight}{2.3} \\
8 & 100.0 & 100.0 & 100.0 & 100.0 & 96.2 & \textcolor{pencillight}{2.0} & \textcolor{pencillight}{1.5} & \textcolor{pencillight}{1.7} & \textcolor{pencillight}{2.2} & 100.0 & 100.0 & 100.0 & 99.9 & \textcolor{pencillight}{2.3} \\
12 & 99.9 & 100.0 & 100.0 & 100.0 & 99.9 & \textcolor{pencillight}{1.9} & \textcolor{pencillight}{1.3} & \textcolor{pencillight}{1.6} & \textcolor{pencillight}{2.1} & 98.9 & 100.0 & 100.0 & 99.9 & \textcolor{pencillight}{2.3} \\
\bottomrule
\end{tabular}

%% file: tables/gol_denoising_steps/gol_denoising_steps.tex
\begin{tabular}{@{}rlll@{}}
\toprule
Steps & $H = 5$ & $H = 7$ & $H = 10$ \\
\midrule
1 & 89.2\pmci{2.1} & 19.6\pmci{2.6} & 2.4\pmci{1.2} \\
3 & 96.4\pmci{1.4} & 80.2\pmci{2.6} & 2.0\pmci{1.1} \\
5 & 98.8\pmci{0.9} & 95.5\pmci{1.5} & 2.8\pmci{1.3} \\
10 & 99.4\pmci{0.8} & 96.1\pmci{1.4} & 2.6\pmci{1.2} \\
20 & 99.5\pmci{0.7} & 97.2\pmci{1.3} & 2.7\pmci{1.2} \\
40 & 99.5\pmci{0.7} & 97.2\pmci{1.3} & 2.6\pmci{1.2} \\
60 & 99.5\pmci{0.7} & 97.3\pmci{1.2} & 2.5\pmci{1.2} \\
80 & 99.4\pmci{0.8} & 97.3\pmci{1.2} & 2.6\pmci{1.2} \\
100 & 99.5\pmci{0.7} & 97.6\pmci{1.2} & 2.5\pmci{1.2} \\
\bottomrule
\end{tabular}

%% file: tables/gol_h10_generations/gol_h10_generations.tex
\setlength{\tabcolsep}{3pt}
\begin{tabular}{@{}lcccccccc@{}}
\toprule
Generation & 1--3 & 4 & 5 & 6 & 7 & 8 & 9 & 10 \\
\midrule
Correct & 100.0 & 99.7 & 97.8 & 72.4 & 17.0 & 4.1 & 2.7 & 2.6 \\
Rule successor & 100.0 & 99.7 & 97.9 & 73.0 & 18.3 & 5.6 & 5.7 & 11.9 \\
\bottomrule
\end{tabular}

%% file: tables/dataset/dataset.tex
\begin{tabular}{@{}llrlrr@{}}
\toprule
& & & & \multicolumn{2}{c@{}}{Future frames} \\
\cmidrule(l){5-6}
Game & Board & Techniques & Cues & Median & Range \\
\midrule
Akari & $7\times7$ & 5 & Yes & 9 & 4--18 \\
Putteria & $5\times5$ & 4 & Yes & 12 & 6--19 \\
Pencils & $4\times4$ & 5 & Yes & 8 & 5--14 \\
LITS & $6\times6$ & 4 & No & 11 & 4--21 \\
Aqre & $6\times6$ & 5 & Yes & 7 & 2--18 \\
Guide Arrow & $6\times6$ & 6 & No & 7 & 4--20 \\
Double Choco & $4\times4$ & 3 & Yes & 8 & 2--17 \\
Shikaku & $8\times8$ & 3 & Yes & 8 & 3--20 \\
Creek & $5\times5$ & 3 & Yes & 7 & 2--16 \\
Sashigane & $6\times6$ & 3 & Yes & 6 & 3--14 \\
\bottomrule
\end{tabular}

%% file: tables/puzzle_games_full/training.tex
\begin{tabular}{@{}l rr rr rr rr@{}}
\toprule
& \multicolumn{2}{c}{Direct} & \multicolumn{2}{c}{Joint} & \multicolumn{2}{c}{AR} & \multicolumn{2}{c@{}}{AR rollout} \\
\cmidrule(lr){2-3}\cmidrule(lr){4-5}\cmidrule(lr){6-7}\cmidrule(l){8-9}
Game & Trained & Selected & Trained & Selected & Trained & Selected & Frames & NFE \\
\midrule
Akari & 20k & 15k & 30k & 25k & 20k & 15k & 10.5 & 52.6 \\
Aqre & 20k & 20k & 80k & 80k & 80k & 77.5k & 8.3 & 41.7 \\
Creek & 20k & 15k & 50k & 42.5k & 50k & 42.5k & 8.3 & 41.6 \\
Double Choco & 20k & 17.5k & 50k & 50k & 70k & 65k & 9.9 & 49.6 \\
Guide Arrow & 20k & 20k & 50k & 47.5k & 40k & 32.5k & 8.1 & 40.6 \\
LITS & 20k & 17.5k & 100k & 100k & 100k & 87.5k & 12.1 & 60.5 \\
Pencils & 20k & 20k & 30k & 30k & 50k & 40k & 10.3 & 51.4 \\
Putteria & 20k & 17.5k & 35k & 35k & 35k & 30k & 12.5 & 62.3 \\
Sashigane & 20k & 17.5k & 20k & 20k & 50k & 47.5k & 7.0 & 35.2 \\
Shikaku & 20k & 12.5k & 60k & 47.5k & 100k & 87.5k & 9.7 & 48.3 \\
\bottomrule
\end{tabular}

%% file: tables/puzzle_games_full/paired.tex
\begin{tabular}{@{}lrrrrrr@{}}
\toprule
& \multicolumn{2}{c}{AR $-$ joint} & \multicolumn{2}{c}{AR $-$ direct} & \multicolumn{2}{c@{}}{Joint $-$ direct} \\
\cmidrule(lr){2-3}\cmidrule(lr){4-5}\cmidrule(l){6-7}
Game & Difference & $p$ & Difference & $p$ & Difference & $p$ \\
\midrule
Akari & $+$19.3 {\footnotesize[16.4, 22.2]} & $<$0.001 & $+$27.1 {\footnotesize[24.0, 30.2]} & $<$0.001 & $+$7.8 {\footnotesize[4.5, 11.1]} & $<$0.001 \\
Aqre & $+$3.1 {\footnotesize[$-$0.1, 6.3]} & 0.37 & $+$9.7 {\footnotesize[6.2, 13.3]} & $<$0.001 & $+$6.6 {\footnotesize[3.5, 9.8]} & $<$0.001 \\
Creek & $+$11.7 {\footnotesize[9.1, 14.4]} & $<$0.001 & $+$3.2 {\footnotesize[0.8, 5.7]} & 0.12 & $-$8.5 {\footnotesize[$-$11.2, $-$5.8]} & $<$0.001 \\
Double Choco & $+$10.5 {\footnotesize[6.8, 14.1]} & $<$0.001 & $+$16.0 {\footnotesize[12.3, 19.6]} & $<$0.001 & $+$5.5 {\footnotesize[2.4, 8.6]} & 0.007 \\
Guide Arrow & $+$6.9 {\footnotesize[4.6, 9.2]} & $<$0.001 & $+$5.2 {\footnotesize[3.0, 7.4]} & $<$0.001 & $-$1.7 {\footnotesize[$-$4.0, 0.6]} & 0.72 \\
LITS & $+$14.9 {\footnotesize[11.0, 18.8]} & $<$0.001 & $+$4.3 {\footnotesize[0.7, 8.0]} & 0.21 & $-$10.6 {\footnotesize[$-$14.0, $-$7.1]} & $<$0.001 \\
Pencils & $+$2.9 {\footnotesize[0.4, 5.3]} & 0.21 & $+$11.7 {\footnotesize[8.9, 14.5]} & $<$0.001 & $+$8.8 {\footnotesize[6.2, 11.4]} & $<$0.001 \\
Putteria & $+$17.1 {\footnotesize[14.5, 19.9]} & $<$0.001 & $+$27.1 {\footnotesize[24.0, 30.3]} & $<$0.001 & $+$10.0 {\footnotesize[6.8, 13.3]} & $<$0.001 \\
Sashigane & $+$1.9 {\footnotesize[$-$1.3, 5.1]} & 0.82 & $+$8.5 {\footnotesize[5.0, 11.9]} & $<$0.001 & $+$6.6 {\footnotesize[3.4, 9.8]} & $<$0.001 \\
Shikaku & $-$1.3 {\footnotesize[$-$5.3, 2.8]} & 0.82 & $+$2.2 {\footnotesize[$-$1.7, 6.2]} & 0.82 & $+$3.5 {\footnotesize[$-$0.1, 7.1]} & 0.37 \\
\bottomrule
\end{tabular}

%% file: tables/puzzle_games_full/equal40k.tex
\begin{tabular}{@{}l rr rr r@{}}
\toprule
& \multicolumn{2}{c}{Updates} & \multicolumn{2}{c}{Solved} & \\
\cmidrule(lr){2-3}\cmidrule(lr){4-5}
Game & Joint & AR & Joint & AR & AR $-$ joint \\
\midrule
Akari & 25k & 15k & 74.1 & 93.4 & $+$19.3 {\footnotesize[16.4, 22.2]} \\
Aqre & 40k & 37.5k & 66.8 & 75.8 & $+$9.0 {\footnotesize[5.5, 12.5]} \\
Creek & 37.5k & 40k & 78.9 & 91.0 & $+$12.1 {\footnotesize[9.3, 15.0]} \\
Double Choco & 40k & 35k & 40.7 & 46.5 & $+$5.8 {\footnotesize[2.2, 9.4]} \\
Guide Arrow & 30k & 32.5k & 83.4 & 94.0 & $+$10.6 {\footnotesize[8.0, 13.2]} \\
LITS & 40k & 40k & 24.1 & 53.0 & $+$28.9 {\footnotesize[25.3, 32.4]} \\
Pencils & 30k & 40k & 87.1 & 90.0 & $+$2.9 {\footnotesize[0.4, 5.3]} \\
Putteria & 35k & 30k & 78.7 & 95.8 & $+$17.1 {\footnotesize[14.5, 19.9]} \\
Sashigane & 20k & 35k & 64.3 & 64.9 & $+$0.6 {\footnotesize[$-$2.6, 3.9]} \\
Shikaku & 22.5k & 37.5k & 36.3 & 33.8 & $-$2.5 {\footnotesize[$-$6.4, 1.5]} \\
\bottomrule
\end{tabular}

%% file: tables/puzzle_games_full/thirds.tex
\begin{tabular}{@{}lccc rrr rrr@{}}
\toprule
& \multicolumn{3}{c}{Future states} & \multicolumn{3}{c}{AR $-$ joint} & \multicolumn{3}{c@{}}{Joint $-$ direct} \\
\cmidrule(lr){2-4}\cmidrule(lr){5-7}\cmidrule(l){8-10}
Game & Short & Medium & Long & Short & Long & Change & Short & Long & Change \\
\midrule
Akari & 4--8 & 9--10 & 11--18 & $+$9.5 & $+$30.1 & $+$20.6 {\footnotesize[13.5, 28.0]} & $+$9.5 & $+$4.2 & $-$5.2 {\footnotesize[$-$13.4, 2.9]} \\
Aqre & 2--6 & 7--8 & 9--15 & $-$2.4 & $+$9.4 & $+$11.8 {\footnotesize[4.6, 19.1]} & $+$4.5 & $+$7.1 & $+$2.6 {\footnotesize[$-$4.9, 10.3]} \\
Creek & 3--5 & 6--7 & 8--15 & $+$5.2 & $+$21.4 & $+$16.2 {\footnotesize[9.0, 23.3]} & $-$6.0 & $-$16.6 & $-$10.6 {\footnotesize[$-$17.8, $-$3.4]} \\
Double Choco & 2--6 & 7--8 & 9--14 & $+$4.6 & $+$21.0 & $+$16.4 {\footnotesize[7.6, 25.3]} & $+$6.3 & $+$1.3 & $-$5.0 {\footnotesize[$-$12.8, 2.7]} \\
Guide Arrow & 4--6 & 7 & 8--18 & $+$3.9 & $+$11.3 & $+$7.4 {\footnotesize[2.4, 12.4]} & $-$0.7 & $-$2.5 & $-$1.8 {\footnotesize[$-$7.0, 3.4]} \\
LITS & 5--10 & 11--12 & 13--20 & $+$10.1 & $+$12.5 & $+$2.4 {\footnotesize[$-$6.5, 11.5]} & $-$7.7 & $-$8.7 & $-$1.0 {\footnotesize[$-$9.3, 7.3]} \\
Pencils & 5--7 & 8--9 & 10--14 & $+$1.3 & $+$3.2 & $+$2.0 {\footnotesize[$-$4.7, 8.7]} & $+$13.2 & $+$5.6 & $-$7.5 {\footnotesize[$-$14.7, $-$0.5]} \\
Putteria & 6--10 & 11--12 & 13--18 & $+$7.8 & $+$27.9 & $+$20.1 {\footnotesize[13.6, 26.6]} & $+$9.3 & $+$7.4 & $-$2.0 {\footnotesize[$-$9.7, 5.7]} \\
Sashigane & 3--5 & 6 & 7--13 & $-$0.5 & $+$5.7 & $+$6.2 {\footnotesize[$-$1.3, 13.6]} & $+$6.0 & $+$2.7 & $-$3.3 {\footnotesize[$-$10.7, 4.0]} \\
Shikaku & 4--7 & 8--9 & 10--18 & $-$3.2 & $-$3.1 & $+$0.1 {\footnotesize[$-$10.0, 9.8]} & $+$4.3 & $+$5.9 & $+$1.6 {\footnotesize[$-$7.0, 10.4]} \\
\midrule
Mean & & & & & & $+$10.3 {\footnotesize[7.9, 12.6]} & & & \\
\bottomrule
\end{tabular}

%% file: tables/exposure_cost/exposure_cost.tex
\begin{tabular}{@{}llrrrr@{}}
\toprule
Task & Scheme & Updates & Target tokens & Frames & NFE \\
\midrule
\multicolumn{6}{@{}l}{\emph{LingBot-Video 1.3B}} \\
GoL, $H=2$ & Direct & 20k & 184M & 1.0 & 40.0 \\
 & Joint & 20k & 645M & 2.0 & 40.0 \\
 & AR & 15k & 138M & 2.0 & 10.0 \\
GoL, $H=5$ & Direct & 20k & 184M & 1.0 & 40.0 \\
 & Joint & 20k & 691M & 5.0 & 40.0 \\
 & AR & 20k & 184M & 5.0 & 25.0 \\
GoL, $H=7$ & Direct & 20k & 184M & 1.0 & 40.0 \\
 & Joint & 20k & 645M & 7.0 & 40.0 \\
 & AR & 20k & 184M & 7.0 & 35.0 \\
GoL, $H=10$ & Direct & 20k & 184M & 1.0 & 40.0 \\
 & Joint & 17.5k & 806M & 10.0 & 40.0 \\
 & AR & 20k & 184M & 10.0 & 50.0 \\
Akari & Direct & 15k & 276M & 1.0 & 40.0 \\
 & Joint & 17.5k & 1,193M & 9.6 & 40.0 \\
 & AR & 15k & 276M & 10.6 & 53.0 \\
\midrule
\multicolumn{6}{@{}l}{\emph{Wan2.2 5B}} \\
GoL, $H=2$ & Direct & 15k & 35M & 1.0 & 40.0 \\
 & Joint & 20k & 161M & 2.0 & 40.0 \\
 & AR & 5k & 12M & 2.0 & 10.0 \\
GoL, $H=5$ & Direct & 20k & 46M & 1.0 & 40.0 \\
 & Joint & 12.5k & 108M & 5.0 & 40.0 \\
 & AR & 20k & 46M & 5.0 & 25.0 \\
GoL, $H=7$ & Direct & 20k & 46M & 1.0 & 40.0 \\
 & Joint & 37.5k & 302M & 7.0 & 40.0 \\
 & AR & 15k & 35M & 7.0 & 35.0 \\
GoL, $H=10$ & Direct & 20k & 46M & 1.0 & 40.0 \\
 & Joint & 20k & 230M & 10.0 & 40.0 \\
 & AR & 17.5k & 40M & 10.0 & 50.0 \\
\bottomrule
\end{tabular}

%% file: tables/compute/compute.tex
\begin{tabular}{@{}lr@{}}
\toprule
Experiments & GPU-hours \\
\midrule
Game of Life (Sec.~\ref{sec:results_gol}) & 1,300 \\
Denoising in joint generation (Sec.~\ref{sec:results_joint}) & 200 \\
Puzzle games (Sec.~\ref{sec:results_puzzles}) & 5,200 \\
Trajectory controls (Sec.~\ref{sec:results_controls}) & 1,400 \\
\midrule
Total & 8,100 \\
\bottomrule
\end{tabular}

%% file: tables/akari_controls_full/akari_controls_full.tex
\begin{tabular}{@{}llrrrrrr@{}}
\toprule
Training trajectory & Scheme & Steps & Final & Any frame & Frames & NFE & At cap \\
\midrule
Original (deductions with cues) & Joint & 40 & 71.6\pmci{2.9} & 71.7\pmci{2.9} & 9.6 & 40.0 & -- \\
 & AR & 5 & \textbf{93.4}\pmci{1.8} & \textbf{93.6}\pmci{1.7} & 10.5 & 52.6 & 0 \\
\addlinespace
Original frames, shuffled & Joint & 40 & 74.6\pmci{2.8} & 74.8\pmci{2.8} & 9.6 & 40.0 & -- \\
 & AR & 5 & 10.7\pmci{2.1} & 34.0\pmci{3.0} & 14.6 & 73.2 & 47 \\
 & AR & 10 & 16.9\pmci{2.5} & 43.1\pmci{3.1} & 14.3 & 142.5 & 39 \\
\addlinespace
Bulb frames only, solver order & Joint & 40 & 79.4\pmci{2.7} & 79.5\pmci{2.7} & 7.2 & 40.0 & -- \\
 & AR & 5 & 84.1\pmci{2.4} & 84.3\pmci{2.4} & 8.0 & 40.2 & 0 \\
 & AR & 10 & 84.5\pmci{2.4} & 84.7\pmci{2.4} & 8.1 & 80.6 & 0 \\
\addlinespace
Same bulbs, random order & Joint & 40 & 71.4\pmci{2.9} & 71.5\pmci{2.9} & 7.2 & 40.0 & -- \\
 & AR & 5 & 34.5\pmci{3.1} & 35.0\pmci{3.1} & 7.5 & 37.6 & 0 \\
 & AR & 10 & 34.6\pmci{3.1} & 35.3\pmci{3.1} & 7.6 & 76.4 & 0 \\
\addlinespace
Input copies, then solution copies & Joint & 40 & 58.6\pmci{3.1} & 58.6\pmci{3.1} & 9.6 & 40.0 & -- \\
\addlinespace
Gaussian noise, then solution & Joint & 40 & 56.8\pmci{3.1} & 56.8\pmci{3.1} & 9.6 & 40.0 & -- \\
\midrule
Direct prediction & Direct & 40 & 66.3\pmci{3.0} & 66.3\pmci{3.0} & 1.0 & 40.0 & -- \\
\bottomrule
\end{tabular}

%% file: tables/akari_removed_frames/akari_removed_frames.tex
\begin{tabular}{@{}lrrll@{}}
\toprule
Removed frames & Puzzles & Length & Joint change & AR change \\
\midrule
0 & 328 & 6.8 & $+2.4$ [$-0.3$, 5.2] & $-1.5$ [$-3.7$, 0.3] \\
1 & 862 & 7.8 & $+9.3$ [6.7, 11.9] & $-3.8$ [$-5.6$, $-2.2$] \\
2 & 1,046 & 9.1 & $+9.5$ [6.8, 12.0] & $-8.8$ [$-11.0$, $-6.6$] \\
3 & 820 & 10.3 & $+8.4$ [4.9, 11.8] & $-13.9$ [$-17.1$, $-10.9$] \\
4 & 559 & 11.5 & $+10.6$ [6.3, 15.0] & $-15.7$ [$-19.9$, $-11.6$] \\
5 or more & 385 & 13.3 & $+1.8$ [$-3.6$, 7.3] & $-23.6$ [$-28.8$, $-18.7$] \\
\midrule
All & 4,000 & 9.6 & $+8.1$ [6.6, 9.5] & $-10.6$ [$-11.8$, $-9.4$] \\
\bottomrule
\end{tabular}

%% file: tables/joint_fixed_length/lengths.tex
\begin{tabular}{@{}lrrrrrrrr@{}}
\toprule
& \multicolumn{2}{c}{Shortest length} & \multicolumn{2}{c}{Rounded mean length} & \multicolumn{2}{c}{Longest length} & \multicolumn{1}{c}{Reference length} & \\
\cmidrule(lr){2-3}\cmidrule(lr){4-5}\cmidrule(lr){6-7}\cmidrule(lr){8-8}
Game & Frames & \markjoint\,Joint & Frames & \markjoint\,Joint & Frames & \markjoint\,Joint & \markjoint\,Joint & \markar\,AR \\
\midrule
Akari & 5 & 33.6\pmci{3.0} & 10 & 70.8\pmci{2.9} & 17 & 56.0\pmci{3.1} & 74.1\pmci{2.9} & 93.4\pmci{1.8} \\
Aqre & 3 & 41.8\pmci{3.1} & 8 & 76.3\pmci{2.8} & 15 & 72.3\pmci{2.9} & 78.7\pmci{2.7} & 81.8\pmci{2.6} \\
Creek & 3 & 28.5\pmci{2.9} & 7 & 80.6\pmci{2.6} & 15 & 79.3\pmci{2.7} & 80.3\pmci{2.6} & 92.0\pmci{1.9} \\
Guide Arrow & 4 & 60.2\pmci{3.1} & 7 & 86.6\pmci{2.3} & 15 & 84.0\pmci{2.5} & 87.1\pmci{2.3} & 94.0\pmci{1.7} \\
Pencils & 5 & 79.1\pmci{2.7} & 9 & 85.9\pmci{2.3} & 14 & 81.2\pmci{2.6} & 87.1\pmci{2.3} & 90.0\pmci{2.1} \\
Putteria & 6 & 52.5\pmci{3.1} & 11 & 76.2\pmci{2.8} & 17 & 76.1\pmci{2.8} & 78.7\pmci{2.7} & 95.8\pmci{1.5} \\
\midrule
All six &  & 49.3\pmci{1.3} &  & 79.4\pmci{1.1} &  & 74.8\pmci{1.2} & 81.0\pmci{1.1} & 91.2\pmci{0.8} \\
\bottomrule
\end{tabular}

%% file: tables/joint_fixed_length/mismatch.tex
\begin{tabular}{@{}llrrrrrrrr@{}}
\toprule
& & \multicolumn{8}{c@{}}{Frames generated $-$ reference length} \\
\cmidrule(l){3-10}
Game & Generation & $\le -4$ & $-3$ & $-2$ & $-1$ & $+1$ & $+2$ & $+3$ & $\ge +4$ \\
\midrule
Akari & \markjoint\,Joint, fixed length & 21.3\pmci{3.2} & 46.2\pmci{6.8} & 61.3\pmci{7.0} & 67.5\pmci{7.4} & 78.4\pmci{6.7} & 78.1\pmci{6.9} & 75.5\pmci{7.7} & 58.5\pmci{3.1} \\
 & \markjoint\,Joint, reference length & 65.3\pmci{3.6} & 75.0\pmci{6.4} & 81.9\pmci{6.0} & 69.8\pmci{7.3} & 79.5\pmci{6.6} & 77.5\pmci{6.9} & 81.8\pmci{7.2} & 77.2\pmci{2.7} \\
 & \markar\,AR & 90.9\pmci{2.4} & 94.2\pmci{4.1} & 94.0\pmci{4.3} & 92.3\pmci{5.1} & 96.6\pmci{3.9} & 94.1\pmci{4.7} & 95.8\pmci{4.7} & 94.2\pmci{1.7} \\
\addlinespace
Aqre & \markjoint\,Joint, fixed length & 32.1\pmci{3.5} & 59.2\pmci{7.5} & 65.6\pmci{6.6} & 73.0\pmci{6.8} & 80.3\pmci{5.6} & 90.4\pmci{6.5} & 85.3\pmci{6.2} & 73.5\pmci{2.9} \\
 & \markjoint\,Joint, reference length & 73.3\pmci{3.3} & 78.2\pmci{6.8} & 81.7\pmci{5.7} & 77.2\pmci{6.5} & 82.9\pmci{5.4} & 87.2\pmci{7.0} & 86.5\pmci{6.0} & 80.0\pmci{2.7} \\
 & \markar\,AR & 79.1\pmci{3.1} & 75.9\pmci{6.9} & 87.2\pmci{5.1} & 83.1\pmci{6.0} & 83.8\pmci{5.3} & 80.0\pmci{7.9} & 87.6\pmci{5.8} & 82.6\pmci{2.5} \\
\addlinespace
Creek & \markjoint\,Joint, fixed length & 17.9\pmci{3.5} & 31.5\pmci{5.9} & 46.4\pmci{6.0} & 68.8\pmci{6.4} & 91.4\pmci{4.5} & 93.0\pmci{4.7} & 91.4\pmci{8.9} & 79.9\pmci{2.6} \\
 & \markjoint\,Joint, reference length & 69.6\pmci{4.0} & 85.0\pmci{4.9} & 80.1\pmci{5.2} & 77.4\pmci{6.0} & 89.6\pmci{4.8} & 86.6\pmci{5.7} & 90.0\pmci{9.3} & 81.1\pmci{2.6} \\
 & \markar\,AR & 87.9\pmci{3.1} & 95.0\pmci{3.4} & 88.8\pmci{4.4} & 92.8\pmci{4.2} & 95.5\pmci{3.7} & 93.0\pmci{4.7} & 94.3\pmci{8.1} & 92.5\pmci{1.8} \\
\addlinespace
Guide Arrow & \markjoint\,Joint, fixed length & 45.7\pmci{4.6} & 58.8\pmci{6.2} & 76.5\pmci{5.1} & 84.9\pmci{4.2} & 93.7\pmci{4.2} & 94.9\pmci{4.4} & 77.8\pmci{12.8} & 84.7\pmci{2.5} \\
 & \markjoint\,Joint, reference length & 78.0\pmci{4.1} & 83.1\pmci{5.1} & 91.5\pmci{3.7} & 90.1\pmci{3.7} & 93.2\pmci{4.3} & 92.0\pmci{5.0} & 87.0\pmci{11.5} & 87.8\pmci{2.3} \\
 & \markar\,AR & 91.5\pmci{3.0} & 91.0\pmci{4.2} & 96.4\pmci{2.8} & 94.5\pmci{3.0} & 98.1\pmci{3.0} & 94.9\pmci{4.4} & 96.3\pmci{8.9} & 94.4\pmci{1.7} \\
\addlinespace
Pencils & \markjoint\,Joint, fixed length & 77.5\pmci{4.1} & 79.8\pmci{5.0} & 79.2\pmci{5.1} & 86.7\pmci{5.2} & 86.1\pmci{4.9} & 85.3\pmci{5.0} & 86.9\pmci{5.6} & 81.2\pmci{2.8} \\
 & \markjoint\,Joint, reference length & 84.9\pmci{3.7} & 86.0\pmci{4.5} & 86.3\pmci{4.5} & 90.8\pmci{4.6} & 87.3\pmci{4.7} & 87.3\pmci{4.7} & 88.0\pmci{5.4} & 88.1\pmci{2.4} \\
 & \markar\,AR & 88.2\pmci{3.4} & 90.8\pmci{3.9} & 89.1\pmci{4.2} & 90.8\pmci{4.6} & 90.5\pmci{4.3} & 90.8\pmci{4.3} & 90.1\pmci{5.1} & 90.5\pmci{2.2} \\
\addlinespace
Putteria & \markjoint\,Joint, fixed length & 49.3\pmci{3.2} & 61.8\pmci{8.0} & 72.8\pmci{6.1} & 76.4\pmci{6.8} & 84.0\pmci{5.7} & 69.1\pmci{9.2} & 74.2\pmci{6.8} & 80.6\pmci{2.9} \\
 & \markjoint\,Joint, reference length & 74.9\pmci{2.9} & 69.1\pmci{7.8} & 82.6\pmci{5.4} & 79.8\pmci{6.6} & 85.4\pmci{5.5} & 69.1\pmci{9.2} & 78.5\pmci{6.5} & 83.0\pmci{2.8} \\
 & \markar\,AR & 94.9\pmci{1.7} & 96.1\pmci{4.4} & 98.3\pmci{2.6} & 94.9\pmci{4.3} & 97.1\pmci{3.3} & 92.7\pmci{6.5} & 97.3\pmci{3.5} & 96.5\pmci{1.5} \\
\midrule
All six & \markjoint\,Joint, fixed length & 39.2\pmci{1.6} & 56.5\pmci{2.7} & 67.5\pmci{2.5} & 77.4\pmci{2.4} & 85.8\pmci{2.1} & 86.0\pmci{2.3} & 81.4\pmci{2.9} & 76.1\pmci{1.2} \\
 & \markjoint\,Joint, reference length & 73.6\pmci{1.5} & 80.6\pmci{2.3} & 84.4\pmci{2.0} & 82.3\pmci{2.2} & 86.5\pmci{2.0} & 84.4\pmci{2.4} & 84.5\pmci{2.7} & 82.7\pmci{1.1} \\
 & \markar\,AR & 88.9\pmci{1.1} & 90.8\pmci{1.7} & 92.3\pmci{1.5} & 91.7\pmci{1.7} & 93.2\pmci{1.6} & 91.3\pmci{1.9} & 93.0\pmci{2.0} & 91.7\pmci{0.8} \\
\bottomrule
\end{tabular}

%% file: tables/joint_fixed_length/ratio.tex
\begin{tabular}{@{}lrrrrrrrr@{}}
\toprule
& \multicolumn{8}{c@{}}{Frames generated $-$ reference length} \\
\cmidrule(l){2-9}
Game & $\le -4$ & $-3$ & $-2$ & $-1$ & $+1$ & $+2$ & $+3$ & $\ge +4$ \\
\midrule
Akari & 32.7\pmci{4.6} & 61.5\pmci{8.8} & 74.8\pmci{7.6} & 96.6\pmci{7.2} & 98.6\pmci{5.8} & 100.8\pmci{6.8} & 92.3\pmci{7.8} & 75.9\pmci{4.0} \\
Aqre & 43.8\pmci{4.7} & 75.7\pmci{8.8} & 80.3\pmci{7.8} & 94.5\pmci{7.6} & 96.9\pmci{5.2} & 103.7\pmci{6.2} & 98.6\pmci{5.7} & 91.9\pmci{3.5} \\
Creek & 25.8\pmci{4.6} & 37.1\pmci{6.6} & 57.9\pmci{7.3} & 88.9\pmci{6.6} & 102.0\pmci{3.8} & 107.5\pmci{5.7} & 101.6\pmci{7.4} & 98.5\pmci{3.1} \\
Guide Arrow & 58.5\pmci{6.0} & 70.8\pmci{7.3} & 83.6\pmci{5.3} & 94.2\pmci{3.9} & 100.5\pmci{2.8} & 103.1\pmci{4.0} & 89.4\pmci{17.2} & 96.5\pmci{2.7} \\
Pencils & 91.3\pmci{4.4} & 92.8\pmci{4.9} & 91.8\pmci{4.9} & 95.5\pmci{4.2} & 98.6\pmci{3.3} & 97.7\pmci{4.3} & 98.8\pmci{5.1} & 92.1\pmci{2.5} \\
Putteria & 65.7\pmci{4.4} & 89.5\pmci{11.6} & 88.1\pmci{6.0} & 95.8\pmci{6.6} & 98.3\pmci{5.0} & 100.0\pmci{9.6} & 94.5\pmci{6.3} & 97.1\pmci{2.8} \\
\midrule
All six & 53.2\pmci{2.0} & 70.1\pmci{3.1} & 80.0\pmci{2.6} & 94.1\pmci{2.3} & 99.2\pmci{1.7} & 102.0\pmci{2.3} & 96.4\pmci{2.9} & 92.0\pmci{1.3} \\
\bottomrule
\end{tabular}